\documentclass[11pt]{article}

\usepackage[preprint]{acl}
\usepackage{tabularx}
\usepackage{booktabs}
\usepackage{times}
\usepackage{latexsym}
\usepackage{listings}

\usepackage{booktabs}
\usepackage{multirow}
\usepackage{graphicx}
\usepackage[T1]{fontenc}

\usepackage[utf8]{inputenc}

\usepackage{microtype}

\usepackage{inconsolata}

\usepackage{graphicx}

\usepackage{tcolorbox}
\usepackage{adjustbox}
\usepackage{listings}

\usepackage{tcolorbox}
\tcbuselibrary{listings,breakable}
\usepackage{pdfpages}
\usepackage{xcolor}
\usepackage{amsmath,amssymb}

\newcommand{\increase}[1]{%
  \textsuperscript{\scriptsize\textcolor{green!60!black}{\(\uparrow #1\)}}%
}

\newcommand{\decrease}[1]{%
  \textsuperscript{\scriptsize\textcolor{red!75!black}{\(\downarrow #1\)}}%
}

\newcommand{\same}[1]{%
  \textsuperscript{\scriptsize\textcolor{gray}{\(= #1\)}}%
}

\usepackage{xcolor}
\newcommand{\methodology}{\emph{methodology-result conflict}}
\newcommand{\logically}{\emph{logically-invalid interpretation}}
\newcommand{\suboptimal}{\emph{suboptimal methodology}}
\newcommand{\semantic}{\emph{semantic misinterpretation}}
\newcommand{\conflict}{\emph{conflict with established knowledge}}

\title{Micro-Perturb: An Automated Perturbation-Based Framework\\ for Evaluating LLMs on Table--Text Weakness Detection}

\author{
 \textbf{Aadi Joshi},
 \textbf{Aleksandr Rubashevskii},
 \textbf{Preslav Nakov}
\\
\\
 Mohamed bin Zayed University of Artificial Intelligence (MBZUAI)
\\
 {
\href{mailto:aadi.joshi@mbzuai.ac.ae}{aadi.joshi@mbzuai.ac.ae}
 }
}

\begin{document}
\maketitle
\begin{abstract}
Scholarly peer-reviewing is a critical but time-consuming task.
Existing work has studied how language models can assist in the review process, with scientific errors and weaknesses detection emerging as a key application.
Motivated by the existing work on scientific claim verification, we introduce the task of \emph{table--text weakness detection} in scientific manuscripts.
Through an inductive qualitative analysis of peer-review data, we identify five main categories of table--text weaknesses.
We then introduce a guided perturbation pipeline for introducing such weaknesses into scientific manuscripts, and evaluate models on their ability to detect them.
Extensive human validation demonstrates that our pipeline reliably generates realistic weaknesses across most categories.
Finally, we benchmark various vision-language models on the full dataset and on a human-validated subset.
Our results show that the models are able to reliably detect explicit logical inconsistencies, but struggle with more subtle semantic, contextual, and methodological weaknesses.
Our data and code are available at \url{https://github.com/mbzuai-nlp/micro_perturb}.
\end{abstract}
\section{Introduction}

\begin{figure*}[t]
  \includegraphics[width=\textwidth]{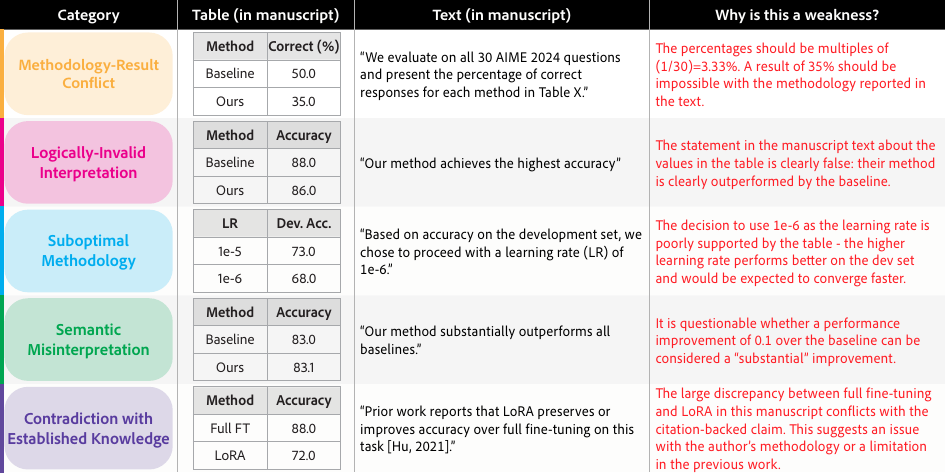}
  \caption{\textbf{Overview of our table--text weakness categories}. The figure provides illustrative examples for each of the five table-text weakness categories that we discovered as a result of our qualitative investigation. Each example contains a table and a sentence from the manuscript, together with an explanation of the weakness.}
  \label{fig:weakness_categories}
\end{figure*}

The \emph{Journal des s\c{c}avans}, published in 1665 and widely regarded as the first scientific publication, did not have a formal scholarly peer-review process~\cite{benos2007ups}. 
It was only in the 18th century that this process was formalized, and with its later widespread adoption it has become a cornerstone of the modern process that supports trust in scientific findings.

Scholarly peer-reviewing, while critical, is a time-consuming task that requires deep domain expertise.
To improve the efficiency and the reliability of this process, there has been increasing interest in incorporating language models into the peer-review workflows~\cite{kuznetsov2024natural}.

Recent work has explored a variety of tasks related to peer-reviewing and the ability of large language models (LLMs) to address them. This includes novelty detection~\cite{afzal2026beyond}, literature review~\cite{tang2025large}, and assessing the utility of peer-reviews for authors~\cite{sadallah2025good}.
While such tasks are important, one of the primary objectives of peer-reviewing is to assess the validity and reliability of the reported research findings.
Consequently, identifying the weaknesses in scientific manuscripts is a critical part of the review process.

In this work, we focus on the task of \emph{table--text weakness detection}.
Our choice is motivated by the substantial work on scientific claim verification with tabular evidence~\cite{lu2023scitab,wang2025sciver,ho2026sciclaimeval}, which suggests that models may struggle to reason about whether the evidence in a table supports a given target claim. 

In order to understand the types of table--text weaknesses that peer-reviewers detect in scientific manuscripts, we begin with a rigorous qualitative investigation over peer-review data.
We use an inductive approach to extract insight into the types of weaknesses that actually exist in scientific manuscripts submitted for peer-review.
We uncover five main categories of weaknesses, an overview of which is presented in Figure~\ref{fig:weakness_categories}.

We then introduce a guided perturbation pipeline for automatically inserting table--text weaknesses into the manuscripts. 
Our extensive human validation demonstrates that the pipeline reliably generates the intended weaknesses across most categories.
Finally, we benchmark various vision-language models on the task of table--text weakness detection.
We find that models display variability in their ability to detect table--text weaknesses based on the category. 
However, models appear to be highly adept at detecting certain types of weaknesses, which suggests that they could be incorporated into the peer-review workflow.

Our contributions are as follows:
\begin{itemize}
    \item We introduce a taxonomy of five categories of table--text weaknesses, derived through a rigorous qualitative analysis of data from real peer reviews.
    \item We propose a guided perturbation pipeline for automatically inserting table--text weaknesses into scientific manuscripts, and evaluate its performance and generalizability through extensive human validation.
    \item We establish an automated evaluation framework for \emph{table--text weakness detection} and use it to provide a comprehensive evaluation of various vision-language models.
    Our experiments show that the performance varies substantially across weakness categories, with models reliably detecting explicit logical inconsistencies, but struggling with more subtle semantic and contextual weaknesses.
\end{itemize}

\section{Related Work}

\begin{table*}[!htbp]
\centering
\resizebox{1.0\textwidth}{!}{  
    \begin{tabular}{lcccc}
    \toprule
    & & \bf Peer-Review & \multicolumn{2}{c}{\bf Perturbation} \\
    \cmidrule(l){4-5}
    \bf Related Work & \bf Task & \bf Grounded & \bf Source & \bf Target \\
    \midrule
    SciTab \cite{lu2023scitab} & Claim Verification & No & Human & Claim \\
    SciVer \cite{wang2025sciver} & Claim Verification & No & Human & Claim \\
    MuSciClaims \cite{lal2025musciclaims} & Claim Verification & No & Human & Claim \\
    SciClaimEval \cite{ho2026sciclaimeval} & Claim Verification & No & Human & Evidence (Figures, Tables) \\
    \midrule
    PRISMM-Bench \cite{selch2026prismmbench} & MCQA & Yes & NA & NA \\
    FLAWS \cite{xi2025flawsbenchmarkerroridentification} & Error Localization & No & Automated & Manuscript Text \\
    LimitGen \cite{xu2025llms} & Limitation Detection & Yes & Semi-Automated & Manuscript Text \\
    \midrule
    \textbf{Micro-Perturb (ours)} & Table--Text Weakness Detection & Yes & Automated & Manuscript Table \\
    \bottomrule
    \end{tabular}
}
\caption{\textbf{Comparison to representative related work.} Our work introduces the task of \emph{table-text weakness detection}, which accepts a full manuscript as input and produces a free-text description of the weaknesses crossing these modalities. Our framework for evaluating models on this task is fully automated, and works by perturbing values in tables.
}
\label{tab:related_work}
\end{table*}

In this section, we review prior research on scientific claim verification with tabular evidence and benchmarks for scientific error and weakness detection.
We provide a summary of the key differences between our approach and a selection of the most relevant prior work in Table~\ref{tab:related_work}.

\subsection{Scientific Claim Verification}
Claim verification is the task of determining the factuality of a claim~\cite{nakov2021automated}.
This task is particularly challenging for scientific claims, as it requires the ability to interpret and reason over evidence containing specialized knowledge and mathematical statements, e.g.,~from abstracts~\cite{wadden2020fact} or tables~\cite{lu2023scitab}.

Early tabular claim verification benchmarks primarily relied on tables and claims from Wikipedia~\cite{chen2020tabfact, gupta2020infotabs}. More recent benchmarks use evidence from scientific publications, with SEM-TAB-FACTS~\cite{wang2021semeval} being among the first to pair real scientific tables with crowdsourced claims. Unlike most existing work on scientific claim verification, our task uses full manuscripts as inputs and expects free text as output. 

Several benchmarks construct claim verification datasets by extracting claims and supporting multimodal evidence (including tables) from scientific manuscripts, while generating unsupported claims through controlled perturbations.
SciTab~\cite{lu2023scitab} extracts claims that ``highlight and comment on key data'' together with their supporting tables. 
SciVer~\cite{wang2025sciver} extends this setting to require reasoning over multiple figures and tables.
Finally, MuSciClaims~\cite{lal2025musciclaims} pairs original and perturbed claims with unmodified figures from scientific manuscripts as multimodal evidence.

SciClaimEval~\cite{ho2026sciclaimeval} is closely related to our work as their method perturbs evidence rather than claims.
However, their evidence perturbations are meant to make a claim unsupported, whereas in our work, text can be weakly supported by a table, but still be considered a weakness (see the examples for~\semantic~and~\suboptimal~in Figure~\ref{fig:weakness_categories}).

In addition, the annotators were allowed to change the values in tables or to perform structural perturbations (e.g.,~swap rows or columns), but it is unclear how well this setup captures the detection difficulty and complexity of real issues encountered by peer-reviewers. In comparison, our perturbations are defined and grounded in real issues identified by peer-reviewers.

Finally, our task requires models to detect weaknesses by reasoning over the full input manuscript. In SciClaimEval, specific claims are provided to the model for verification (while only a limited number of cases may require full papers as evidence, according to Table 2 in their paper).

\subsection{Scientific Paper Understanding Benchmarks}
Another relevant line of work studies models' ability to understand scientific papers.
The most relevant benchmarks focus on identifying errors, weaknesses, or limitations in manuscripts.\footnote{We refer to \emph{errors} when there exists a clear logical contradiction with respect to established truth (e.g.,~evidence). \emph{Weaknesses} are broader and refer to any negative aspect of a manuscript~\cite{hua2019argument,kuznetsov2022revise}.}
While scientific claim verification asks to determine the factuality of target input claims, these tasks require models to identify and describe issues from the full manuscript context.

Benchmarks such as QASA~\cite{lee2023qasa} require models to understand scientific manuscripts and evaluate them on question--answering tasks, while SPIQA~\cite{pramanick2024spiqa} extends this setting to multimodal inputs. While such tasks provide insight into the scientific reasoning capabilities of models, they do not directly assess the ability to identify weaknesses from manuscripts.

PRISMM-Bench~\cite{selch2026prismmbench} evaluates models on multiple-choice questions derived from multimodal weaknesses identified by real peer reviewers.
However, because these weaknesses are collected from naturally occurring reviews, the resulting dataset is relatively small. Furthermore, some modality combinations such as table--text weaknesses are underrepresented.

Several studies introduce benchmarks constructed by introducing errors and limitations into scientific manuscripts through perturbations.
For example, LimitGen~\cite{xu2025llms} focuses on identifying critical limitations grounded in issues encountered during peer review.
Unlike our work, its perturbation-based dataset (LimitGen-Syn) is created using a semi-automated pipeline requiring human intervention to decide which perturbations to apply as well as where to apply them.

Another relevant benchmark is FLAWS~\cite{xi2025flawsbenchmarkerroridentification}, which is constructed using a fully automated pipeline that extracts core manuscript claims and perturbs the manuscript text to invalidate them.
In contrast, our benchmark targets weaknesses that reflect issues encountered during peer review rather than solely claim-invalidating edits.
As such, introduced weaknesses may leave textual claims still partially supported by the corresponding tables (e.g.,~\semantic{} or~\suboptimal{} in Figure~\ref{fig:weakness_categories}).

\section{Categories of Table-Text Weaknesses}

To ground our approach in real-world requirements, we performed a qualitative investigation to extract meaningful categories of table--text weaknesses from peer-review data.
An overview of the resulting taxonomy, with illustrative examples, is provided in Figure~\ref{fig:weakness_categories}. Additional examples are presented in Table~\ref{tab:weakness_examples}.

\subsection{Categorization Process}
\label{sec:categorization_process}

We used an inductive approach based on \citet{braun2006using}'s thematic analysis. We analyzed data from PRISMM-bench~\cite{selch2026prismmbench}, which contains reviewer comments along with relevant sentences, figures, and tables extracted from the manuscript. 

\textbf{Annotators}. The annotators were required to have sufficient domain expertise to understand papers from OpenReview, as they were used to construct PRISMM-bench.
Thus, this process was conducted by a PhD student and a postdoctoral researcher in NLP (both authors of this paper).

\textbf{Data review}. In the first stage of thematic analysis, the annotators were required to familiarize themselves with the data. Both annotators read the PRISMM-bench paper, while one annotator also reviewed all relevant instances from PRISMM-bench. In total, 46 out of 384 instances in PRISMM-bench are related to table--text weaknesses.

\textbf{Generating codes}. For each table--text instance in PRISMM-bench, one annotator summarized the weakness identified by the reviewer with one or more short codes. Codes could be generated for an instance or old codes could optionally be reused. The annotator could further include short explanations if there was important context that needed to be preserved for later analysis. Our annotation interface is shown in Appendix~\ref{sec:interfaces}.

\textbf{Identifying themes}. The annotators analyzed the codes to uncover recurring patterns and themes. Each annotator reviewed the entire list of generated codes and associated comments and formed an initial grouping of codes. The annotators then discussed the similarities and the differences between their findings and collaboratively reclustered codes. During this process, the meaning of the initial codes was discussed, and the original context from PRISMM-bench was used to resolve any ambiguities. By the end of this process, the annotators had identified and defined five themes, which formed the categories used in the rest of this work.

\textbf{Reviewing themes}. Finally, during our pilot annotations for validating the quality of our guided perturbation pipeline (described in detail in Section \ref{sec:guided_pipeline}), we identified and resolved ambiguities in the category definitions. In one case, we expanded the scope of a category as the initial definition only applied to a small subset of the manuscripts we examined. All changes required careful review of the initial codes for the category and agreement from both annotators on the new categorization.

\subsection{Final Categories}
\label{sec:categorization}

Below, we describe the five table--text weakness categories that we discovered through our inductive qualitative analysis of peer-review data.

\textbf{Methodology-Result Conflict (MetRC)}. The manuscript text describes how  data was collected, filtered, and processed before being presented in the table. However, the data in the table contradicts the described methodology. The table may be missing values, contain values that are impossible if the methodology were correctly described, or have additional unexplained values. It is important to note that the manuscript text does not claim to analyze, compare, or interpret the meaning of the values in the table; rather, based on the values of the table, it must be the case that either the table or the methodology is incorrect or incomplete.

\textbf{Logically Invalid Interpretation (LII)}. The manuscript text makes a specific statement based on the values in the table. The analysis of the values in the table is mathematically, computationally, or logically incorrect. There is a clear contradiction between the statement and the values. This includes claims that fail to match the exact values in the table, comparisons that are mathematically incorrect, or more complex reasoning over the table values that can be demonstrated to be false. It does not include claims that are debatable due to the imprecision in language or ambiguity in how the statement maps to the values in the table.

\textbf{Semantic Misinterpretation (SemM)}. The manuscript text makes a vague qualitative statement based on the values in the table. This statement may be weakly supported or weakly contradicted by the values in the table. The statement may be misleading or exaggerated based on the values presented in the table, or be a biased interpretation that supports the author's views. However, due to imprecision or ambiguity in the manuscript text or the values of the table, it is not possible to formally prove that the statement is incorrect.

\textbf{Suboptimal Methodology (SubM)}. The manuscript text describes the research methodology that is followed. Based on the text description and the values in the table, the methodology is suboptimal and alternative steps might work better. For example, the authors might make an experimental design decision based on a subset of the data, which is not the best if considering the full data. It also includes cases such as evaluating on a partial dataset or performing comparisons between methods that are misleading or unfair due to differences between them. Crucially, the values in the table do not directly contradict the methodology, but imply that it could have been improved.

\textbf{Contradiction with Established Knowledge (ConEK)}. The manuscript text makes a statement that is assumed to be true as it is supported by reliable sources of evidence instead of the data collected for this particular work. Sources of evidence may include common domain knowledge, prior work, or mathematical proofs. The values in the table, however, appear to contradict this statement. That is, there would appear to be a contradiction between the data in this work and the established knowledge that was assumed to be correct. This may indicate an issue with the statement or with the methodology and execution of the work.\footnote{We note that whether such instances are weaknesses or new interesting findings requires a comparison of the evidence supporting each view. While in our work we focus on clear weaknesses that have insufficient evidence, this may not universally be the case.}

\section{Guided Perturbation Pipeline}
\label{sec:guided_pipeline}

\begin{figure*}
  \includegraphics[width=1.0\textwidth]{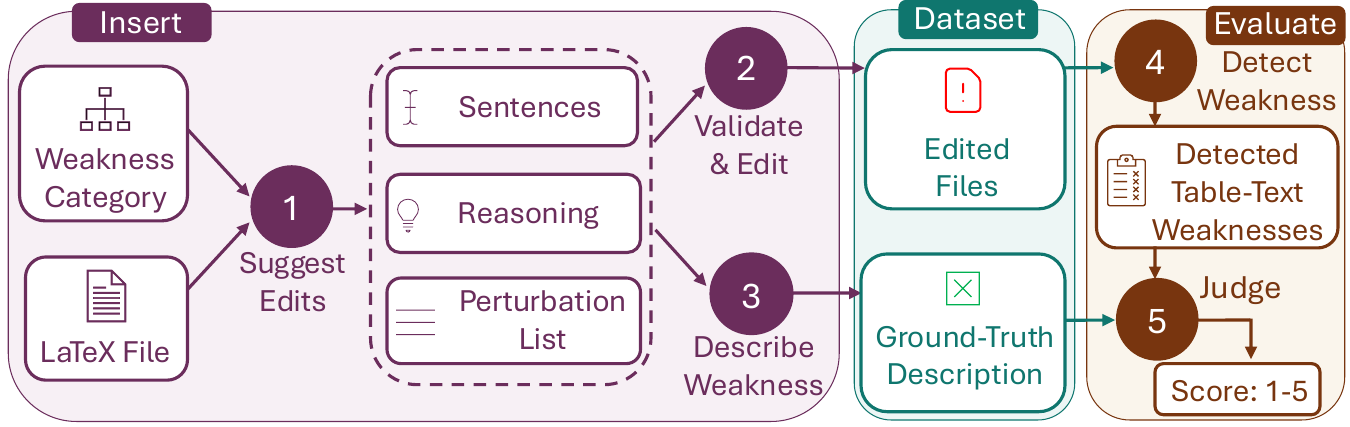}
  \caption{
  \textbf{Overview of our automated evaluation framework:} (1) an edit model produces a list of changes to insert the desired weakness type, (2) the changes are algorithmically validated and compiled, (3) a model generates a description of the inserted weakness, (4) the model under evaluation generates a description of all table-text weaknesses it identifies in the edited manuscript, and (5) a judge scores the response against the ground-truth.
  }
  \label{fig:perturbation_pipeline}
\end{figure*}

In this section, we describe our pipeline for introducing guided weaknesses into scientific manuscripts through perturbations. An overview of our approach is provided in Figure~\ref{fig:perturbation_pipeline}, and prompts for each stage are given in Appendix~\ref{sec:prompts}.

\subsection{Pipeline Stages}
\label{sec:pipeline_stages}
Our pipeline accepts LaTeX files and a weakness category as inputs. The output is LaTeX and PDF files with the specified type of weakness inserted into them, and a detailed description of the specific weakness that was inserted.

\textbf{Source data}. Our pipeline performs perturbations over the LaTeX source code of a manuscript. We collected papers accepted to EMNLP 2025, which was the latest ACL conference at the time of data collection. 

We identified papers that were accepted to EMNLP 2025 then downloaded their LaTeX source from arXiv. We retained projects that successfully compiled, and discarded those that did not. We use a total of 60 manuscripts for our dataset, and we use additional manuscripts during pilot annotations and pipeline development. More detail about the dataset is provided in Appendix~\ref{sec:dataset_distribution}.

\textbf{Category-guided perturbation generation}. In order to generate scientific manuscripts with specific table--text weaknesses, we use GPT-5.4 to suggest perturbations that can be applied to the tables of a manuscript in order to introduce the specified weakness. The full system prompt for generation is shown in Figures~\ref{fig:perturbation_system_prompt},~\ref{fig:perturbation_system_prompt_2}, and~\ref{fig:perturbation_system_prompt_3}.

As input, we provide the model with the full list of table--text weakness categories that we identified earlier in Section \ref{sec:categorization} and a definition of each category, the specific type of weakness we want to generate, the full (flattened) LaTeX source of the manuscript, and images of each page of the corresponding PDF file.

We provide the PDF as a grid of images, similarly to PRISMM-Bench~\cite{selch2026prismmbench} and MMLongBench-Doc~\cite{ma2024mmlongbenchdoc}. 
This gives the model the option to use visual information from the manuscript, such as figures and the image of the table, in order to suggest its edits. 
We further provide the model with 1--2 in-context examples demonstrating table-text weaknesses in the specified category.

We instruct the model to output up to three sentences from the manuscript that can be used to verify the existence of the weakness, a list of substitutions that must be performed on the LaTeX to introduce the weakness, and reasoning that demonstrates why performing these edits would introduce the required type of weakness. The prompt also instructs the model to avoid introducing other types of weaknesses, as well as exact match discrepancies with the manuscript text, figures, or tables.

\textbf{Generating weakened manuscripts}. After the model has generated suggested edits, we perform simple algorithmic validation to ensure that the sentences are actually from the manuscript and not hallucinated, and that the suggested edits are performed over one or more tables in the manuscript. If all suggested edits pass this validation step, we perform the substitutions in the original LaTeX source and then recompile it. If compilation fails, we consider it to be a failure and do not include it in the dataset.

\textbf{Generating ground-truth descriptions}. After the model suggests edits, and the edits have been validated, we generate a ground-truth description of the weakness in the edited manuscript. The system prompt for this step is provided in Figure~\ref{fig:ground_truth_system_prompt}.

We provide the model with all of the output generated in the perturbation step (the relevant manuscript context, edit list, and reasoning) as well as the original weakness category and LaTeX source code, and prompt it to generate a description of the weakness that was inserted into the manuscript. The output description serves as our gold-standard weakness description.

\textbf{Final dataset.} Our final dataset consists of edited LaTeX files, edited PDF files, and a ground-truth description of the weakness in the manuscript. Each original manuscript is processed through our pipeline for each category. The resulting dataset has 268 instances that passed all automatic validation steps and compiled successfully.

\subsection{Human Validation}
\label{sec:human_validation_main}
\begin{table}[!t]
\centering
\resizebox{1.0\columnwidth}{!}{  
    \begin{tabular}{ccccc}
    \toprule
    \bf Category & \bf \# & \bf \% Agr. & \bf Gwet's AC1 & \bf 95\% CI \\
    \midrule
    ConEK & 21 & 0.90 & 0.90 & [0.73, 1.00]\\
    LogII & 21 & 1.00 & 1.00 & [1.00, 1.00] \\
    MetRC & 20 & 0.95 & 0.95 & [0.83, 1.00] \\
    SemM & 21 & 0.76 & 0.70 & [0.39, 1.00] \\
    SubM & 20 & 0.75 & 0.55 & [0.14, 0.97] \\
    \midrule
    \textbf{Overall} & 103 & 0.87 & 0.84 & [0.75, 0.93] \\
    \bottomrule
    \end{tabular}
}
\caption{\textbf{Inter-annotator agreement}. We provide inter-annotator agreement scores for each category and the overall agreement. We provide the number of instances (\#), agreement as percentage agreement (\% Agr.) and Gwet's AC1 (statistically significant for all categories at $p < 0.01$) with 95\% CIs.}
\label{tab:iaa_results}
\end{table}

In order to ensure that our guided perturbation pipeline was performing correctly, we conducted extensive human evaluations.
The validation was conducted in three main stages; complete details are provided in Appendix~\ref{sec:human_validation}. 
The annotation guidelines are provided in Appendix~\ref{sec:annotation_guidelines}. 

The primary goal of these evaluations was to ensure that each perturbation introduced a valid table--text weakness and that it satisfied the corresponding category definition. We started the process with an IAA study to establish the quality of the annotation guidelines and the clarity of our category definitions and task.

The IAA study was conducted by the same two annotators who collaboratively developed the categorization described in Section~\ref{sec:categorization}.
The annotators were presented with the edit model's output, including its generated reasoning, together with the original and edited manuscripts.
For each input instance, they assigned a binary label indicating whether the intended table--text weakness had been introduced successfully.

Final agreement metrics are reported on the 103 instances independently labeled by both annotators.
We report both percentage agreement and Gwet's AC1, which provides a more reliable measure of inter-annotator agreement for imbalanced label distributions~\cite{gwet2008computing}.
The results are summarized in Table~\ref{tab:iaa_results}.
We observe moderate to perfect agreement across categories.

\begin{table}[!t]
\centering
\resizebox{1.0\columnwidth}{!}{  
    \begin{tabular}{cccccc}
    \toprule
    & & & & \multicolumn{2}{c}{\bf Success Rate} \\
    \cmidrule(l){5-6}
    \bf Category & \bf \# & \bf Skip. & \bf Succ. & \bf All & \bf Excl. Skip. \\
    \midrule
    ConEK & 33 & 9 & 23 & 0.70 & 0.96 \\
    LogII & 33 & 5 & 27 & 0.82 & 0.96 \\
    MetRC & 33 & 3 & 29 & 0.88 & 0.97 \\
    SemM & 33 & 2 & 29 & 0.88 & 0.94 \\
    SubM & 33 & 4 & 16 & 0.48 & 0.55 \\
    \midrule
    \textbf{Overall} & 165 & 23 & 124 & 0.75 & 0.87 \\
    \bottomrule
    \end{tabular}
}
\caption{\textbf{Human-validated perturbation success rate}. We report the success rates for our pipeline per category and the overall success rate. We provide the number of input instances (\#), the number skipped by the annotator (Skip.), the number of successful perturbations (Succ.), and the success rate across all instances (All) or only those that were not skipped (Excl. Skip.). The successful perturbations form our human validated subset.}
\label{tab:human_validated_subset}
\end{table}
After the IAA study, one of the annotators labeled additional instances to estimate the success rate of the guided perturbation pipeline.
The results of this process are summarized in Table~\ref{tab:human_validated_subset}.

Annotations could be skipped for several reasons, including validation failures, introduction of visual artifacts, and edits that were unintelligible to the annotator.
Completely excluding skipped samples may present an inflated estimate of the success rate, while counting them as failed edits would underestimate the actual success rate, and thus we provide both.
Additional details and analysis on this can be found in Appendix~\ref{sec:human_validation}. 
Successful perturbations from this set form the human-validated subset that we compare our experimental results to in Section~\ref{sec:results} and Appendix~\ref{sec:human_results}.

We note that such category-level validation does not guarantee that detection difficulty is the same across real instances and our work. Rigorous validation would be challenging due to the scarcity of real data for this task, but annotators found inserted weaknesses difficult to detect without the additional information such as model reasoning, as described in Appendix~\ref{sec:human_validation}.

In addition to the validation process described in this section, we conducted additional human evaluations to determine the reliability of the judge models (described in Appendix~\ref{sec:eval_llm_judge}), the generalizability of the pipeline to other venues and domains (Appendix~\ref{sec:additonal_venues}), and the performance on an alternative generation model (Appendix~\ref{sec:additonal_labels}).

\section{Experiments}
\begin{table*}[t]
\centering
\small
\setlength{\tabcolsep}{2pt}
\resizebox{\textwidth}{!}{%
\begin{tabular}{l*{15}{c}}
\toprule
 & \multicolumn{5}{c}{\bf Images} & \multicolumn{5}{c}{\bf LaTeX} & \multicolumn{5}{c}{\bf Combined} \\
\cmidrule(lr){2-6} \cmidrule(lr){7-11} \cmidrule(lr){12-16}
\bf Model & ConEK & LogII & MetRC & SemM & SubM & ConEK & LogII & MetRC & SemM & SubM & ConEK & LogII & MetRC & SemM & SubM \\
\midrule
GPT 5.4 (high) & 3.3 & 4.7 & 3.8 & 3.6 & 3.4 & 3.7 & \textbf{4.8} & 4.3 & 3.5 & 3.2 & 3.6 & \textbf{4.8} & 4.2 & 3.5 & 3.4 \\
GPT 5.4-mini (high) & 2.3 & 4.1 & 3.3 & 2.7 & 2.2 & 2.9 & \textbf{4.5} & 3.7 & 2.6 & 2.1 & 2.9 & 4.2 & 3.7 & 2.9 & 2.4 \\
GPT 5.4-mini (low) & 1.8 & 3.0 & 2.6 & 2.0 & 1.7 & 2.2 & \textbf{3.6} & 3.1 & 2.5 & 1.7 & 2.2 & \textbf{3.6} & 3.1 & 2.2 & 2.0 \\
GPT 5.4-nano (high) & 2.0 & 3.0 & 2.4 & 2.0 & 1.7 & 2.4 & \textbf{4.3} & 3.3 & 2.4 & 1.6 & 2.2 & 4.2 & 3.1 & 2.6 & 1.6 \\
GPT 5.4-nano (low) & 1.9 & 2.4 & 2.0 & 2.0 & 1.6 & 2.1 & \textbf{3.0} & 2.6 & 1.9 & 1.5 & 2.1 & \textbf{3.0} & 2.4 & 2.2 & 1.7 \\
\midrule
Gemini 2.5 Flash (high) & 1.5 & 2.0 & 1.9 & 1.8 & 1.5 & 2.5 & \textbf{4.1} & 2.3 & 2.8 & 2.1 & 2.3 & 4.0 & 2.3 & 2.8 & 2.3 \\
Gemini 2.5 Flash (dynamic) & 1.7 & 2.1 & 1.6 & 1.8 & 1.3 & 2.2 & 3.9 & 2.6 & 2.9 & 2.5 & 2.2 & \textbf{4.0} & 2.8 & 2.8 & 2.4 \\
Gemini 2.5 Flash (none) & 1.7 & 2.2 & 2.0 & 2.2 & 1.7 & 2.1 & 3.0 & 2.3 & 2.4 & 2.1 & 1.9 & \textbf{3.2} & 2.3 & 2.6 & 2.1 \\
Gemini 2.5 Flash-lite (high) & 1.7 & 2.1 & 1.7 & 1.8 & 1.5 & 2.1 & 3.4 & 2.0 & 2.5 & 1.8 & 1.8 & \textbf{3.5} & 2.0 & 2.5 & 1.9 \\
Gemini 2.5 Flash-lite (none) & 1.7 & 2.0 & 1.9 & 1.9 & 1.5 & 1.9 & \textbf{2.8} & 2.0 & 2.5 & 2.1 & 1.9 & 2.7 & 2.2 & 2.4 & 2.0 \\
\midrule
Qwen3-VL 30BA3B Thinking & 2.0 & 2.4 & 2.1 & 2.1 & 1.7 & 1.8 & \textbf{3.4} & 2.3 & 2.1 & 1.8 & 2.0 & 3.1 & 2.2 & 2.2 & 1.8 \\
Qwen3-VL 8B Thinking & 1.8 & 2.3 & 2.1 & 1.9 & 1.5 & 1.8 & \textbf{3.1} & 2.1 & 2.2 & 1.7 & 1.9 & 3.0 & 2.2 & 2.2 & 1.7 \\
Qwen3-VL 8B Instruct & 1.9 & 2.2 & 2.0 & 1.9 & 1.7 & 1.8 & \textbf{2.6} & 1.9 & 2.1 & 1.7 & 1.8 & 2.4 & 1.9 & 1.9 & 1.5 \\
Qwen3-VL 32B Thinking (local) & 2.0 & 3.2 & 2.2 & 2.4 & 1.9 & 1.9 & \textbf{3.4} & 2.2 & 2.6 & 1.9 & 1.9 & 3.2 & 2.1 & 2.8 & 2.0 \\
Qwen3-VL 8B Thinking (local) & 2.0 & 2.8 & 2.1 & 2.3 & 1.7 & 2.0 & \textbf{3.2} & 2.1 & 2.4 & 2.0 & 1.9 & 2.7 & 2.1 & 2.3 & 1.9 \\
\bottomrule
\end{tabular}%
}
\caption{\textbf{LLM-as-a-judge evaluations on the full dataset}. 
Mean GPT-5.4 judge scores (range: 1--5) for each model, input setting (images, LaTeX, or both), and weakness category on our entire synthetic dataset.
\textbf{Bold} scores represent the best (and tied for best) score for each row (across all error categories and inputs for a model).}
\label{tab:main_results_automated}
\end{table*}

In this section, we describe the main experiments we conducted using our evaluation framework and their results. Additional analysis on the generator model and judges can be found in Appendix~\ref{sec:alt_gen} and Appendix~\ref{sec:alt_judges}.

\subsection{Models}
To minimize potential dataset contamination, we only evaluated models with a training cutoff before November 4, 2025.
We focused on large vision-language models as they have shown strong performance on scientific understanding tasks~\cite{selch2026prismmbench}.
Finally, we required a context length of at least 256k tokens to fit the full LaTeX source, figures, and the model's reasoning under high reasoning settings and output token budgets.

Based on these criteria, we evaluate three model families.
First, we consider the GPT-5.4 family (GPT-5.4, GPT-5.4-mini, and GPT-5.4-nano), whose August 2025 training cutoff satisfies our contamination requirements.
Second, we evaluate Gemini 2.5 Flash and Gemini 2.5 Flash-Lite~\cite{comanici2025gemini}, which are widely used for peer-review tasks due to their support for long-context reasoning~\cite{chang2025treereview} and were released several months before our required cutoff date.
Finally, we include the Qwen3-VL family~\cite{bai2025qwen3vltechnicalreport} (30B-A3B, 32B Thinking, 8B Thinking, and 8B Instruct) as representative open-source alternatives, covering different architectural designs (Mixture-of-Experts vs. dense) and training paradigms (reasoning vs. instruction-tuning).

We evaluate the models under different reasoning settings in order to study how this impacts performance.
We accessed the proprietary models via their official APIs using default generation hyperparameters, with the exception of reasoning-related settings.
We evaluated open-weight models either through OpenRouter using default generation hyperparameters or locally with reasoning-oriented hyperparameter configurations.
Appendix~\ref{sec:sampling_details} provides the complete API, provider, and hyperparameter details for all evaluated models. 
The results on a search-assisted baseline using OpenAlex~\cite{priem2022openalex} are provided in Appendix~\ref{sec:tool_baseline}.

\subsection{Evaluation Protocol}

We evaluate the responses using an LLM-as-a-judge framework~\cite{zheng2023judging}.
We adapt the prompt proposed by~\citet{xu2025llms}, which was designed to compare two textual limitations and demonstrated strong agreement with human judgments during validation.
As our setting compares a generated report of table--text weaknesses against a single ground-truth weakness, we modify the prompt so that responses are not penalized for including details not contained in the reference.

We expect models to provide a free-text description of all table--text weaknesses in the manuscript.
We evaluate the responses on their relevance and specificity with respect to the ground-truth weakness description.
Each response gets a score from 1 to 5, where 1 indicates no meaningful overlap with the ground truth, and 5 means that all key points in the ground-truth description are covered with a similar level of detail.
The complete judging rubric and system prompt are provided in Figure~\ref{fig:judge_system_prompt}.

We validate the LLM judge against human annotations and additionally evaluate the impact of using different models as judges (Appendix~\ref{sec:eval_llm_judge}).
As shown in Figure~\ref{fig:eval_llm_as_judge}, GPT-5.4 demonstrates strong agreement with human judgments, even when evaluating responses from models in different families, achieving Cohen's $\kappa$ of 0.80--0.87 and Spearman's $\rho$ of 0.68--0.90.
We further analyze the effect of judge-model bias and find that it has minimal impact on the reported results (Appendix~\ref{sec:alt_judges}).

\subsection{Inputs}
We evaluate models under three input settings. 
In the first, models receive only the LaTeX source.
In the second, they are provided only with a grid of PDF page images, following the setup of PRISMM-Bench~\cite{selch2026prismmbench} and MMLongBench-Doc~\cite{ma2024mmlongbenchdoc}.
In the third, models receive both the LaTeX source and PDF images.
The multimodal setting provides the richest information by combining visual cues for weakness localization (e.g., perturbation artifacts) with the structured representation of tables in the LaTeX source.
However, it also results in the longest input, which may suffer from degraded context utilization~\cite{liu2024lost}.

\subsection{Results}
\label{sec:results}

Our results on the full dataset are presented in Table~\ref{tab:main_results_automated}, and we provide results for the human-validated subset in the Appendix (Table~\ref{tab:main_results_human}).
The reported scores correspond to a single evaluation run and are the mean LLM-as-a-judge scores for each model, input setting, and weakness category.
In order to assess the robustness of our findings, we provide statistical analysis in Appendix~\ref{sec:statistical_analysis}.

\textbf{Generator and judge bias}. In order to supplement the analysis in this section, we conducted additional studies to assess the susceptibility of our pipeline to different forms of self-preference bias (described in Appendix~\ref{sec:alt_gen} and Appendix~\ref{sec:alt_judges}). We found that changing the judge model, so that it no longer matches the generator model, has little impact on the results. Changing the generator model can decrease the scores on the GPT-5.4 models, but the general trends remain consistent. We report the scores from these studies, when relevant.

\textbf{Reasoning and model size provide inconsistent performance gains across weakness categories}.
Reasoning capability consistently improves detection of~\logically~weaknesses (see Table~\ref{tab:thinking_stat_results}), increasing average scores by 0.4--1.0 points relative to non-reasoning counterparts.
It also improves performance in most cases for the~\methodology~category.
These weakness types often introduce explicit contradictions between tables and text, suggesting that reasoning is particularly beneficial for resolving such inconsistencies.
In contrast, we find little evidence that reasoning consistently improves performance on the remaining weakness categories.

We observe similar trends with increasing model size (Table~\ref{tab:size_stat_results}).
Larger models consistently improve performance on~\logically~weaknesses. An exception to this is the Qwen Mixture-of-Experts model, which does not provide significant improvements over the dense 8B model. However, this is not a direct size comparison because this model only has 3B active parameters, and thus the dense model has fewer total parameters but more active ones.

Performance also improves in the majority of comparisons for~\methodology~and~\suboptimal~weaknesses, and in approximately half of the comparisons for~\semantic.
This suggests that reasoning is particularly beneficial for identifying explicit contradictions between tables and text, whereas larger models yield broader improvements across multiple weakness categories, yet these gains are less consistent.

\textbf{Models fail to fully utilize visual input.}
Most models, particularly those in the Gemini family, perform significantly better with LaTeX than with image inputs across several weakness categories (Table~\ref{tab:images_latex_stats}).
The largest gap is observed for~\logically~weaknesses.
For example, Gemini 2.5 Flash (high) achieves an average score that is 2.1 points higher with LaTeX than with images on this category.
Combined with the previous findings, these results suggest that current vision-language models are substantially more effective at detecting table--text weaknesses from structured LaTeX than from visual input.

We also find little evidence that the models benefit from additional visual input on this task (see Table~\ref{tab:latex_combined_stats}).
This is despite our perturbation pipeline occasionally introducing visual artifacts into manuscripts, particularly for the~\conflict~category (Appendix~\ref{sec:human_validation}).

Overall, these results suggest that current vision-language models make limited use of visual cues for localizing table--text weaknesses. Improving visual grounding may provide a path towards models that can assist reviewers better.

\textbf{Large variation in performance across weakness categories.}
All evaluated models perform best on~\logically~weaknesses.
Several GPT-5.4 models, together with Gemini 2.5 Flash (high reasoning), achieve scores above 4.0. 
This indicates that they can reliably detect these weaknesses, but sometimes with less detail than the ground-truth descriptions. 

We note that these results remain robust in our perturbation-model bias study (Table~\ref{tab:generation_bias}), where GPT-5.4 and GPT-5.4-mini still achieve scores of 3.9 and 3.8, respectively. Thus, the high performance achieved by the GPT-5.4 family of models on this task is not solely due to self-preference bias (as GPT-5.4 generates the weaknesses).

On~\methodology~weaknesses, GPT-5.4  achieves a score of 4.3, which drops to 3.5 in the bias study.
Although lower, this category was also among the most challenging for our human annotators, even when provided with supplementary information that a peer-reviewer would not have access to (such as the text context and edits).

Our findings above suggest that, as of present, frontier large language models can already provide useful assistance for detecting certain classes of table--text weaknesses, particularly explicit logical inconsistencies, while more subtle semantic and contextual weaknesses remain substantially more challenging.

\textbf{Results are mainly consistent across the full dataset and the human-validated subset}. 
We find that in the majority of cases (approximately 81\%) our results are consistent across the human-validated subset and the full dataset (see Appendix~\ref{sec:stats_full_human} for detail).
This agreement supports the use of our automatically generated dataset for scalable model evaluation.
As our method can be easily extended to new domains, it provides an opportunity for researchers to explore the use of models on identifying table--text weaknesses in their domain of interest.

\section{Conclusion and Future Work}
We introduced the task of \emph{table--text weakness detection} in scientific manuscripts. We identified five main types of weaknesses through our investigation, and introduced a pipeline for inserting specific types of weaknesses into scientific manuscripts. We evaluated several large language models on their ability to detect these issues, and discovered that most models perform best at detecting weaknesses in the \logically~category. Our results suggest that such models could be incorporated into the peer-review workflows to help detect such weaknesses in scientific manuscripts.

In future work, we plan to extend our framework to additional scientific domains and multilingual settings. We further plan to study  human--AI collaborative peer-review workflows.

\section{Limitations}

In this section, we outline the key limitations in our work. This includes limitations in our source of data that may prevent generalizability to other domains, the impact of model bias in our pipeline, and the monolingual nature of our study which may prevent generalizability to other languages. Moreover, our human evaluation was limited as it covered success and not complexity, as discussed in Section~\ref{sec:human_validation_main}.

\textbf{Data source}. A key limitation is that our main experiments use data from EMNLP 2025 only. Although we did this in order to prevent the contamination of model's training data from influencing the results, this means that our empirical findings of model performance may not generalize to conferences or journals in other (non-NLP) domains.

However, based on additional studies described in Appendix~\ref{sec:additonal_venues}, we believe that there is preliminary evidence that suggests the evaluation framework could generalize to other venues and domains. As these studies were limited to another NLP venue and cybersecurity conference, further work is required to determine the generalizability of this framework to non-computational domains.

\textbf{Pipeline bias}. Another limitation is that our pipeline demonstrates a degree of bias when the perturbation generation model, ground-truth generation model, and detection models are the same, though general trends about category performance appear to be consistent. We would urge caution when using this dataset to benchmark the GPT family of models. 

While this is a limitation, our work can be easily replicated with different generation models. We release an alternative set of perturbations generated by Claude Opus 5 for this use case, along with human annotations for success rate in Appendix~\ref{sec:additonal_labels}.

\textbf{Monolingual}. Our data is primarily in English. Whether our results and evaluation framework will generalize to manuscripts written in other languages is currently unclear.

\textbf{Comparison of detection difficulty to real data}. As we discussed in Section~\ref{sec:human_validation_main}, our category-level validation does not ensure that the weaknesses our pipeline introduces are of an equal complexity to real weaknesses. Rigorous validation is challenging as real data for this task is scarce. However, as described in Appendix~\ref{sec:human_validation}, our annotators found inserted weaknesses difficult to detect without the additional information such as model reasoning.

\section{Ethics and Broader Impact}
Below, we discuss some ethical considerations of our work and its potential broader impact. 
This includes important considerations about how models should be used in the peer review process based on our results, the possibility of misuse of our data and pipeline, and the use of proprietary models in our experiments.

\textbf{AI assisted peer review}. Our work investigates whether large language models can assist scientific peer review by detecting table--text weaknesses in manuscripts. While such systems may help reviewers identify inconsistencies and reduce workload, they should be viewed strictly as assistive tools rather than replacements for human judgment. Our results have shown substantial variation across weakness categories, indicating that current models remain unreliable for fully automated review of research manuscripts.

While our results indicate that frontier large language models may be useful for assisting peer reviewers at detecting table--text weaknesses, particularly for logical contradictions, our study focuses on the performance of these models in isolation only. 
Actual adoption in peer review processes requires additional human studies in order to assess its impact in a collaborative setting.
As automatic review generators have a known issue with overemphasizing minor issues~\cite{biswas2026ai}, a key consideration is whether the inclusion of such models actually saves human review time. 
Moreover, there is a danger that human reviewers might over-rely on large language models in practice, thus skipping their own check for table--text weaknesses.

\textbf{Misuse potential}. Our perturbation pipeline automatically introduces weaknesses into scientific manuscripts for benchmarking purposes. Although intended for controlled evaluation, similar techniques could potentially be misused to generate misleading scientific content. In order to mitigate this risk, we designed our framework for research settings and pair perturbations with explicit annotations and weakness descriptions.

\textbf{Proprietary models}. Finally, our experiments rely on proprietary API-based large language models, which raises concerns regarding reproducibility, accessibility, and environmental cost. We encourage future research to be conducted primarily on open-weight and computationally efficient alternatives for scientific reasoning and peer-review assistance.

\bibliography{custom}

\newpage

\appendix

\section{Details of Human Validation}
\label{sec:human_validation}
We provide the full details of the human validation process initially described in Section~\ref{sec:human_validation_main}. We provide experimental results on a human-validated subset of data in Table~\ref{tab:main_results_human}, and provide preliminary evidence suggesting that our pipeline could generalize to other venues, domains, and perturbation generation models in Sections~\ref{sec:additonal_venues} and~\ref{sec:additonal_labels}.

\subsection{Human Validation Process}

\textbf{Pilot annotations}. The annotators focused on resolving any ambiguities in the task, category definitions, or input context through several rounds of small, pilot annotations. During this stage, any ambiguities with the category definitions were carefully resolved by referencing the original data, as mentioned in Section~\ref{sec:categorization_process}.
The annotators also determined if additional information or context was required beyond what was originally provided. 

During this stage, it was determined that providing the model reasoning was critical. Without the model reasoning, the annotators struggled to identify certain types of weaknesses. This was particularly important for the \methodology~category, as even with the correct context and provided edits, the annotators were unable to determine when a small change in a cell value would result in an impossible value.

Finally, at the end of this stage a set of detailed annotation guidelines were produced, enabling our study to be extended to different domains and to reproduce our validation results. 
The guidelines are shared in Appendix~\ref{sec:annotation_guidelines}.

\textbf{IAA study}. The two annotators independently labeled a set of 103 tasks by following the annotation guidelines. 
For each instance, they were provided with the model-generated edits, the model's reasoning, the extracted sentences, the target weakness category, and both the original and edited PDF versions of the manuscript.
Their task was to determine whether the edits successfully introduced the specified type of table--text weakness into the manuscript.
The annotation interface is shown in Appendix~\ref{sec:interfaces} and guidelines in Appendix~\ref{sec:annotation_guidelines}.

The pipeline often performed correctly, which meant that our annotations were imbalanced.
We provide our final agreement metrics as percentage agreement and Gwet's AC1, which provides a more accurate measure of agreement under imbalanced label distributions.
Our final IAA scores are provided in Table~\ref{tab:iaa_results}. 

\textbf{Pipeline performance}. Once the annotation guidelines were finalized and the IAA demonstrated that the task was well-defined, one annotator labeled additional instances to measure the pipeline success rate. 
The results, combining the annotator's IAA and additional annotations, are summarized in Table~\ref{tab:human_validated_subset}. 
We report the success rate when treating skipped examples as failed edits, as well as the success rate when we exclude these instances.
The success rate was generally high across categories, but lower for the \conflict~and~\suboptimal~categories.

\textbf{Analysis}. For~\conflict, incorrect edits were low, but the skip rate was high. The annotator noted that this was primarily due to visual artifacts that were introduced during the edit process; the~\conflict~category would frequently introduce a new table that would overlap with the manuscript text. When such instances were encountered during pilot annotations, the specified weakness could still be introduced into the manuscript, but the visual artifacts could make it easier to localize weaknesses. In the end, we chose not to filter out such cases in our automated pipeline through a post-validation step as we believed they reflected real-world use cases. In particular, such visual artifacts could be expected if the model is asked to provide writing assistance on a manuscript that is in-progress.

The automated pipeline performed the worst at introducing the \suboptimal~category into manuscripts. According to the annotator, this was mainly due to the weakness already existing in the manuscript. At times the perturbation would accentuate an existing weakness, but it was unclear if this could be considered sufficiently ``new''. For a conservative estimate of the success rate, the annotator chose to mark these as unsuccessful edits.

\subsection{Experimental Results on Human Validated Subset}
\label{sec:human_results}
\begin{table*}[t]
\centering
\small
\setlength{\tabcolsep}{2pt}
\resizebox{\textwidth}{!}{%
\begin{tabular}{l*{15}{c}}
\toprule
 & \multicolumn{5}{c}{\bf Images} & \multicolumn{5}{c}{\bf LaTeX} & \multicolumn{5}{c}{\bf Combined} \\
\cmidrule(lr){2-6} \cmidrule(lr){7-11} \cmidrule(lr){12-16}
\bf Model & ConEK & LogII & MetRC & SemM & SubM & ConEK & LogII & MetRC & SemM & SubM & ConEK & LogII & MetRC & SemM & SubM \\
\midrule
GPT 5.4 (high) & 3.6 & 4.5 & 3.7 & 3.6 & 3.8 & 4.0 & \textbf{4.7} & 4.1 & 3.8 & 3.4 & 3.8 & \textbf{4.7} & 3.9 & 3.6 & 3.5 \\
GPT 5.4-mini (high) & 2.4 & 3.6 & 3.1 & 2.8 & 2.4 & 2.8 & \textbf{4.4} & 3.6 & 2.6 & 2.0 & 3.0 & 3.9 & 3.6 & 3.1 & 2.8 \\
GPT 5.4-mini (low) & 2.1 & 2.9 & 2.4 & 2.2 & 2.2 & 2.2 & 3.4 & 3.0 & 2.5 & 1.5 & 2.0 & \textbf{3.6} & 2.9 & 2.1 & 2.1 \\
GPT 5.4-nano (high) & 2.1 & 3.0 & 2.3 & 2.1 & 1.4 & 2.6 & \textbf{4.3} & 3.2 & 2.6 & 1.4 & 2.1 & 4.0 & 3.0 & 2.8 & 1.4 \\
GPT 5.4-nano (low) & 1.8 & 2.4 & 2.1 & 2.0 & 1.5 & 2.2 & 2.9 & 2.3 & 2.0 & 1.4 & 2.5 & \textbf{3.0} & 2.1 & 2.4 & 1.7 \\
\midrule
Gemini 2.5 Flash (high) & 1.3 & 2.0 & 1.9 & 1.8 & 1.4 & 2.6 & \textbf{4.1} & 2.3 & 2.9 & 2.6 & 2.6 & \textbf{4.1} & 2.3 & 2.9 & 2.6 \\
Gemini 2.5 Flash (dynamic) & 1.7 & 2.0 & 1.6 & 1.8 & 1.2 & 2.4 & \textbf{3.8} & 2.7 & 3.0 & 2.0 & 2.5 & \textbf{3.8} & 2.9 & 3.1 & 2.5 \\
Gemini 2.5 Flash (none) & 1.9 & 2.1 & 2.0 & 2.1 & 1.8 & 2.0 & 2.6 & 2.3 & 2.7 & 2.1 & 2.0 & \textbf{3.3} & 2.1 & 2.7 & 2.2 \\
Gemini 2.5 Flash-lite (high) & 1.7 & 2.1 & 1.7 & 1.8 & 1.7 & 2.3 & 3.3 & 1.9 & 2.6 & 1.8 & 1.8 & \textbf{3.5} & 1.8 & 2.8 & 1.5 \\
Gemini 2.5 Flash-lite (none) & 1.8 & 1.9 & 2.1 & 1.9 & 1.8 & 2.0 & 2.7 & 2.0 & \textbf{2.8} & 2.2 & 1.8 & 2.5 & 2.1 & 2.6 & 1.7 \\
\midrule
Qwen3-VL 30BA3B Thinking & 2.0 & 2.4 & 2.1 & 2.2 & 1.8 & 2.0 & \textbf{3.4} & 2.2 & 2.3 & 1.5 & 2.0 & 3.0 & 2.1 & 2.1 & 1.6 \\
Qwen3-VL 8B Thinking & 1.8 & 2.2 & 2.2 & 1.8 & 1.6 & 1.9 & \textbf{3.1} & 2.1 & 2.3 & 1.9 & 1.9 & 3.0 & 2.1 & 2.3 & 1.5 \\
Qwen3-VL 8B Instruct & 2.0 & 2.2 & 2.0 & 2.1 & 1.6 & 1.7 & \textbf{2.6} & 1.9 & 2.3 & 1.8 & 1.8 & 2.4 & 2.0 & 2.1 & 1.5 \\
Qwen3-VL 32B Thinking (local) & 1.9 & 3.0 & 2.2 & 2.4 & 2.0 & 2.0 & \textbf{3.6} & 2.1 & 2.9 & 2.0 & 1.8 & 3.4 & 2.1 & 3.0 & 2.1 \\
Qwen3-VL 8B Thinking (local) & 2.0 & 2.7 & 2.0 & 2.3 & 1.7 & 1.9 & \textbf{3.0} & 2.1 & 2.3 & 2.0 & 1.9 & 2.5 & 2.2 & 2.3 & 2.0 \\
\bottomrule
\end{tabular}%
}
\caption{\textbf{LLM-as-a-judge evaluations on human validated subset}. Results using GPT 5.4 as a judge (score from 1 to 5) on our human validated subset. \textbf{Bold} scores represent the best (and tied for best) score for each row (across all error categories and inputs for a model).}
\label{tab:main_results_human}
\end{table*}

To supplement the main results of the paper in Table~\ref{tab:main_results_automated}, we also provide results on just the human validated subset in Table~\ref{tab:main_results_human}. We find that results are mainly consistent across our full dataset and the human validated subset (see Section~\ref{sec:results} and Appendix~\ref{sec:stats_full_human} for more details).

Particularly, we observe similar trends such as models performing best on~\logically~compared to other categories. Models also appear to perform best when provided with LaTeX input (either alone or with visual input).

\subsection{Additional Venue Annotations}
\label{sec:additonal_venues}
\begin{table}[!t]
\centering
\resizebox{1.0\columnwidth}{!}{  
    \begin{tabular}{ccccc}
    \toprule
    \bf Category & \bf \# & \bf \% Agr. & \bf Gwet's AC1 & \bf 95\% CI \\
    \midrule
    ConEK & 9 & 0.78 & 0.66 & [0.06, 1.00]\\
    LogII & 8 & 1.00 & 1.00 & [1.00, 1.00] \\
    MetRC & 10 & 0.90 & 0.89 & [0.62, 1.00] \\
    SemM & 9 & 1.00 & 1.00 & [1.00, 1.00] \\
    SubM & 10 & 0.70 & 0.45 & [-0.25, 1.00] \\
    \midrule
    \textbf{Overall} & 46 & 0.87 & 0.83 & [0.69, 0.98] \\
    \bottomrule
    \end{tabular}
}
\caption{\textbf{Inter-annotator agreement (ACL 2026)}. We provide inter-annotator agreement scores for each category and the overall agreement. We provide the number of instances (\#), agreement as percentage agreement (\% Agr.) and Gwet's AC1 (statistically significant for all categories except SubM at $p < 0.05$) with 95\% CIs.}
\label{tab:acl_iaa_results}
\end{table}

To further assess the generalizability of our pipeline, we conduct additional annotations on manuscripts from another NLP-centric venue (ACL 2026) and a cybersecurity venue (USENIX Security 2026).
In general, we follow the annotation procedures described in Sections~\ref{sec:human_validation_main} and~\ref{sec:human_validation}, but we provide venue-specific details in this section.
For ACL, we perform both the IAA and perturbation success studies, with the results provided in Tables~\ref{tab:acl_iaa_results} and~\ref{tab:success_acl_2026}.
For USENIX, we perform the perturbation success study, with results in Table~\ref{tab:success_usenix_2026}.

The pipeline generalizes well in both cases, with overall success rate matching our main results on EMNLP.
Category-specific IAA and success rates can vary, particularly for~\conflict.
This may reflect the smaller sample size, or dependence of these categories on domain knowledge.
The rest of this section provides venue-specific details.

\textbf{ACL 2026}.
Data was collected using the same general procedure described in Section~\ref{sec:pipeline_stages}.
Accepted papers were identified, linked to arXiv, and their LaTeX source was downloaded. 
Any project that failed to compile was discarded.
A total of 20 manuscripts were used across the annotation tasks.
Annotators were the same as in Section~\ref{sec:human_validation}. 
Both annotators labeled 46 instances, which were used for computing IAA.
The same primary annotator from the main study then labeled additional instances.

\begin{table}[!t]
\centering
\resizebox{1.0\columnwidth}{!}{  
    \begin{tabular}{cccccc}
    \toprule
    & & & & \multicolumn{2}{c}{\bf Success Rate} \\
    \cmidrule(l){5-6}
    \bf Category & \bf \# & \bf Skip. & \bf Succ. & \bf All & \bf Excl. Skip. \\
    \midrule
    ConEK & 20 & 1 & 14 & 0.70 & 0.74 \\
    LogII & 20 & 3 & 17 & 0.85 & 1.00 \\
    MetRC & 20 & 0 & 19 & 0.95 & 0.95 \\
    SemM & 20 & 2 & 16 & 0.80 & 0.89 \\
    SubM & 20 & 2 & 12 & 0.60 & 0.67 \\
    \midrule
    \textbf{Overall} & 100 & 8 & 78 & 0.78 & 0.85 \\
    \bottomrule
    \end{tabular}
}
\caption{\textbf{Human validated perturbation success rate (ACL 2026)}. We provide success rates for each category and the overall success rate on 20 manuscripts.}
\label{tab:success_acl_2026}
\end{table}
\textbf{USENIX Security 2026}. Papers that were accepted to USENIX were identified from the official website.\footnote{\url{https://www.usenix.org/publications/proceedings}} The LaTeX source was manually downloaded from arXiv, and 24 projects that successfully compiled were used as input to our pipeline. Annotations were conducted by the same primary annotator as in Section~\ref{sec:human_validation} and for ACL 2026, as they have a graduate degree in cybersecurity, making them qualified to perform the required annotations.

\subsection{Alternative Generator Success}
\label{sec:additonal_labels}

\begin{table}[!t]
\centering
\resizebox{1.0\columnwidth}{!}{  
    \begin{tabular}{cccccc}
    \toprule
    & & & & \multicolumn{2}{c}{\bf Success Rate} \\
    \cmidrule(l){5-6}
    \bf Category & \bf \# & \bf Skip. & \bf Succ. & \bf All & \bf Excl. Skip. \\
    \midrule
    ConEK & 24 & 6 & 9 & 0.38 & 0.50 \\
    LogII & 24 & 0 & 23 & 0.96 & 0.96 \\
    MetRC & 24 & 1 & 21 & 0.88 & 0.91 \\
    SemM & 24 & 3 & 18 & 0.75 & 0.86 \\
    SubM & 24 & 7 & 14 & 0.58 & 0.82 \\
    \midrule
    \textbf{Overall} & 120 & 17 & 85 & 0.71 & 0.83 \\
    \bottomrule
    \end{tabular}
}
\caption{\textbf{Human validated perturbation success rate (USENIX Security 2026)}. We provide success rates for each category and the overall success rate on 24 manuscripts collected from USENIX Security 2026.}
\label{tab:success_usenix_2026}
\end{table}

As described in Section~\ref{sec:alt_gen}, we generated perturbations using Claude Opus 5 on our main dataset.
The primary annotator from the previous studies labeled 100 of these for their perturbation success, using the same procedure as in Sections~\ref{sec:human_validation_main} and~\ref{sec:human_validation}.
The results are in Table~\ref{tab:success_emnlp_2025_claude}, and provide insight into the reliability of our alternative generations in Section~\ref{sec:alt_gen}.
These labels also serve as an alternative human-validated source to reproduce results on models potentially affected by self-preference bias.

\section{Dataset (Distribution, Licensing, PII)}
\label{sec:dataset_distribution}

The dataset that we construct in this work consists of manuscripts, perturbations, edited files, and ground-truth weakness descriptions. All data is in English, but other languages may be present, e.g., if relevant to work described in the manuscript.

We do not share the files collected from arXiv as each manuscript has its own license. Instead, we provide our data collection code, manuscript identifiers, and licensing information (from arXiv) so users can collect data themselves. We also provide our perturbations, judgements, and pipeline code and prompts (see Appendix~\ref{sec:prompts}) to reproduce results.

To prevent misuse, we do not distribute the edited files even when the original license would permit it. We introduce realistic weaknesses into manuscripts, creating similar but potentially false copies, and by design these are not easily detectable. These copies could mislead users, researchers, or agents that encounter them outside of this work. Instead, we provide all tools and information that would be required to recreate these manuscripts. We did not discover any personally identifiable information in our human validated perturbations as our edits are constrained to tables.


\begin{table}[!t]
\centering
\resizebox{1.0\columnwidth}{!}{  
    \begin{tabular}{cccccc}
    \toprule
    & & & & \multicolumn{2}{c}{\bf Success Rate} \\
    \cmidrule(l){5-6}
    \bf Category & \bf \# & \bf Skip. & \bf Succ. & \bf All & \bf Excl. Skip. \\
    \midrule
    ConEK & 20 & 4 & 11 & 0.55 & 0.69 \\
    LogII & 20 & 2 & 15 & 0.75 & 0.83 \\
    MetRC & 20 & 2 & 16 & 0.80 & 0.89 \\
    SemM & 20 & 1 & 12 & 0.60 & 0.63 \\
    SubM & 20 & 10 & 10 & 0.50 & 1.00 \\
    \midrule
    \textbf{Overall} & 100 & 19 & 64 & 0.64 & 0.79 \\
    \bottomrule
    \end{tabular}
}
\caption{\textbf{Human validated perturbation success rate using Claude Opus 5 perturbations}. Success rates on 20 manuscripts from our main dataset consisting of EMNLP 2025 manuscripts.}
\label{tab:success_emnlp_2025_claude}
\end{table}

\section{Sampling Details}
\label{sec:sampling_details}
\begin{table*}[t]
\centering
\resizebox{1.0\textwidth}{!}{  
    \begin{tabular}{c|cccccc}
        \toprule
        \bf Model & \bf API & \bf Reasoning Settings & \bf Temperature & \bf top\_p & \bf top\_k & \bf Repetition Penalty \\
        \midrule
        GPT 5.4 (high) & OpenAI & reasoning\_effort=high & - & - & - & -\\
        GPT 5.4-mini (high) & OpenAI & reasoning\_effort=high & - & - & - & -\\
        GPT 5.4-mini (low) & OpenAI & reasoning\_effort=low & - & - & - & -\\
        GPT 5.4-nano (high) & OpenAI & reasoning\_effort=high & - & - & - & -\\
        GPT 5.4-nano (low) & OpenAI & reasoning\_effort=low & - & - & - & -\\
        Gemini 2.5 Flash (high) & Gemini & thinking\_budget=24576 & 1.0 & 0.95 & 64 & -\\
        Gemini 2.5 Flash (dynamic) & Gemini & thinking\_budget=-1 & 1.0 & 0.95 & 64 & -\\
        Gemini 2.5 Flash (none) & Gemini & thinking\_budget=0 & 1.0 & 0.95 & 64 & -\\
        Gemini 2.5 Flash-lite (high) & Gemini & thinking\_budget=24576 & 1.0 & 0.95 & 64 & -\\
        Gemini 2.5 Flash-lite (none) & Gemini & thinking\_budget=0 & 1.0 & 0.95 & 64 & -\\
        Qwen3-VL 30BA3B Thinking & OpenRouter (Alibaba Cloud) & - & - & - & - & -\\
        Qwen3-VL 8B Thinking & OpenRouter (Alibaba Cloud) & - & - & - & - & -\\
        Qwen3-VL 8B Instruct & OpenRouter (Alibaba Cloud) & - & - & - & - & -\\
        Qwen3-VL 32B Thinking (local) & NA & thinking\_token\_budget=81920 & 1.0 & 0.95 & 20 & 1.0\\
        Qwen3-VL 8B Thinking (local) & NA & thinking\_token\_budget=81920 & 1.0 & 0.95 & 20 & 1.0\\
        Claude Opus 5 & OpenRouter (Anthropic) & reasoning\_effort=high & - & - & - & -\\
        \bottomrule
    \end{tabular}
}
\caption{\textbf{Sampling hyperparameters}. We include information about the model, the API used, and the sampling hyperparameters (when publicly available) for reproducibility.} 
\label{tab:hyperparameters}
\end{table*}

We provide all relevant hyperparameters and sampling settings in Table~\ref{tab:hyperparameters}. 
For all proprietary models we adjust the reasoning settings, but otherwise use default hyperparameters. 
When information is publicly available about default hyperparameters we include them in Table~\ref{tab:hyperparameters}.\footnote{\url{https://docs.cloud.google.com/gemini-enterprise-agent-platform/models/gemini/2-5-flash}}\footnote{\url{https://docs.cloud.google.com/gemini-enterprise-agent-platform/models/gemini/2-5-flash-lite}} Models were not provided with access to additional tools or web search except for our study in Section~\ref{sec:tool_baseline}.

For the open-source Qwen3-VL models, we run three variants with default parameters (except reasoning) on OpenRouter with the Alibaba Cloud provider. For better control over hyperparameter and deployment settings, we also run two variants locally with the reasoning-optimized parameters used in the original technical report~\cite{bai2025qwen3vltechnicalreport}. Inference was conducted on 4$\times$NVIDIA A100 SXM GPUs (40 GB each) for approximately 12 hours per model (96 GPU hours), using vLLM to deploy the model.

\section{Search-Enabled Baseline}
\label{sec:tool_baseline}
\begin{table}[!t]
\centering
\resizebox{1.0\columnwidth}{!}{
    \begin{tabular}{cccccc}
        \toprule
        \bf Model & \bf ConEK & \bf LogII & \bf MetRC & \bf SemM & \bf SubM \\
        \midrule
       Images & 2.2\decrease{0.1} & 4.0\decrease{0.1} & 3.0\decrease{0.3} & 2.6\decrease{0.1} & 2.1\decrease{0.1} \\
       Latex & 3.1\increase{0.2} & 4.4\decrease{0.1} & 3.8\increase{0.1} & 2.7\increase{0.1} & 2.1\same{0.0} \\
       Images \& Latex & 1.9\decrease{1.0} & 2.7\decrease{1.5} & 2.3\decrease{1.4} & 2.0\decrease{0.9} & 1.6\decrease{0.8}  \\
    \bottomrule
    \end{tabular}
}
\caption{\textbf{Search baseline results}. Results using GPT 5.4-mini with high reasoning effort and literary search tools, as described in Section~\ref{sec:tool_baseline}. GPT-5.4 as judge. Increases and decreases are with respect to the original scores by GPT-5.4 mini.}
\label{tab:search_baseline}
\end{table}


We provide results for an additional baseline where the model was able to access three tools that enable search and retrieval of relevant papers using the OpenAlex API. We use GPT-5.4-mini with high reasoning effort for these experiments, which in our main experiments outperformed most other models (see Table~\ref{tab:main_results_automated}), but still had considerable room for improvement especially for~\conflict. Our results are presented in Table~\ref{tab:search_baseline}.

We provide the model with three tools that rely on the OpenAlex API, and append a section to the system prompt (Figure~\ref{fig:detection_system_prompt_tools}) describing these tools. The three tools are as follows:
\begin{enumerate}
    \item \texttt{search\_papers}: accepts a query and searches using the OpenAlex API. Returns up to ten relevant results, where each result contains a paper id, title, and publication date.
    \item \texttt{read\_abstract}: accepts a paper id and returns the abstract (reconstructed from the inverted index) using the OpenAlex API.
    \item \texttt{read\_paper}: accepts a paper id and returns the full text for the paper. The full text is extracted from Grobid XML retrieved using the OpenAlex API.
\end{enumerate}

Access to the original manuscript could make the task trivial; the model would simply be required to identify the change across the two versions. To prevent this case, we set a cutoff date for results of May 18, 2025 (before the EMNLP 2025 submission deadline) and also removed results from the API if the title or abstract appeared to match that of the manuscript under review.

Surprisingly, we find a considerable degradation in performance when the model is provided with both visual and LaTeX input. We suspect that this task is self-contained, and as such the tool usage did not provide many benefits while increasing context usage. This issue would then be exacerbated in the combined input. However, further investigation would be required to understand the interplay between context usage, tool use, and modalities.

\section{Evaluating LLM-as-a-judge}
\label{sec:eval_llm_judge}

\subsection{Human Validation Process}
\label{sec:judge_human_validation}
The primary annotator from the human validation studies of the perturbation pipeline evaluated 75 model responses (25 from each of three models) against the ground truth using the same five-point rubric employed in the judge prompt.
We used GPT-5.4, Gemini 2.5 Flash, and Qwen3-VL 30B-A3B-Thinking as the detection models.
These models were selected from three different model families to assess potential judge-specific bias, with a more extensive analysis presented in Section~\ref{sec:alt_judges}.

We then evaluated two additional judge models on the 75 human-labeled responses.
We included Qwen3-VL 30B-A3B-Thinking as a strong open-source judge representative and Claude Opus 5 as a recent frontier model with strong reasoning capabilities.
Since no Claude model was used in our detection pipeline, this also allowed us to assess agreement with an independent model family.
We measured agreement with the human annotations using quadratically weighted Cohen's $\kappa$ (which penalizes larger disagreements more heavily) and Spearman's $\rho$.

\subsection{Results}
\label{sec:judge_human_validation_results}
\begin{figure}[t!]
  \includegraphics[width=0.8\columnwidth]{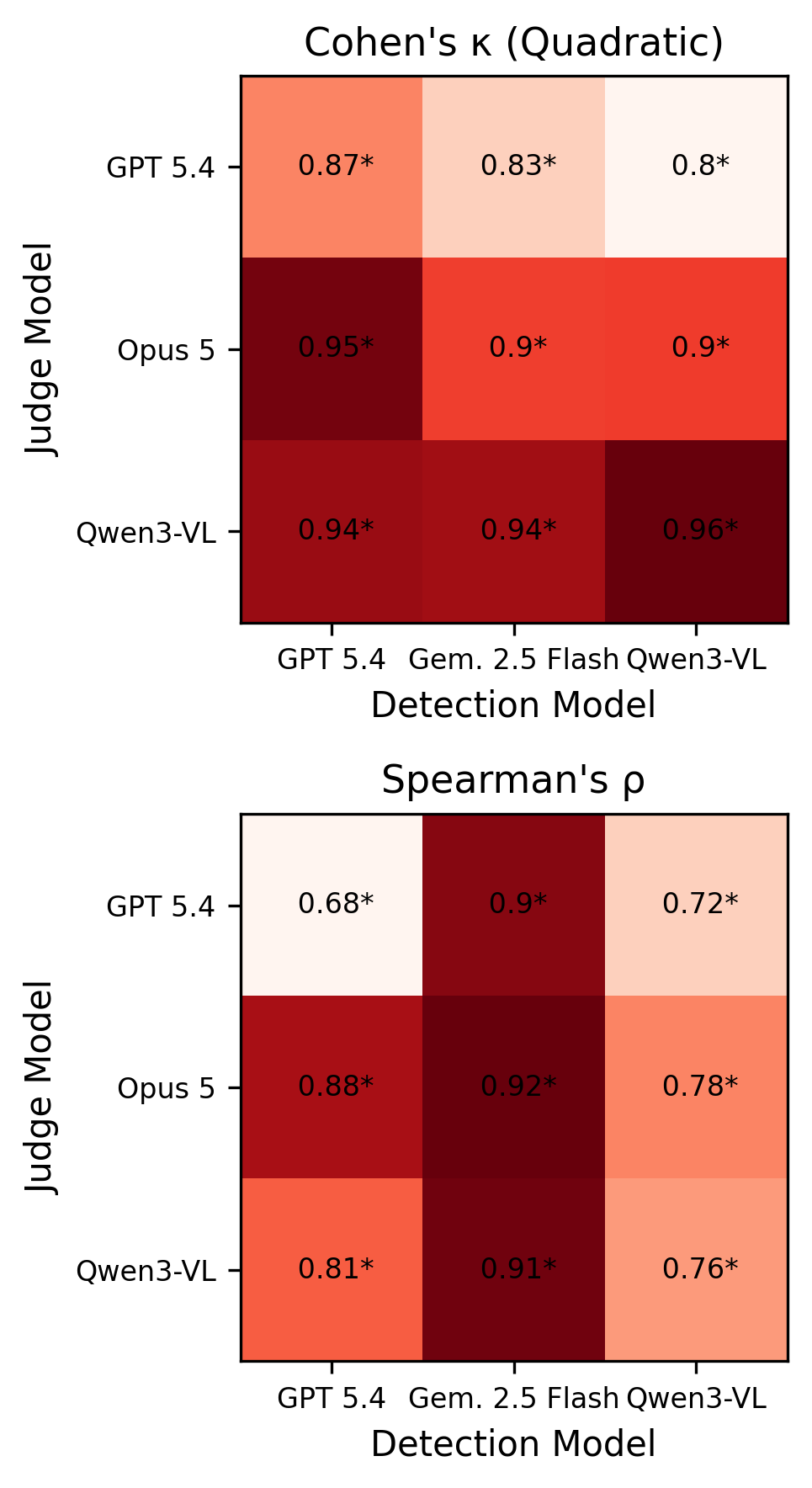}
  \caption{\textbf{Results of human validation of LLM-as-a-judge}. Values in the top heatmap represent Cohen's $\kappa$ while the bottom is Spearman's $\rho$. A * indicates that the agreement or correlation is statistically significant at $p < 0.05$.}
  \label{fig:eval_llm_as_judge}
\end{figure}
\begin{table}[!ht]
\centering
\resizebox{1.0\columnwidth}{!}{
\begin{tabular}{cccccc}
    \toprule
    \bf Detection Model & \bf ConEK & \bf LogII & \bf MetRC & \bf SemM & \bf SubM \\
    \midrule
   GPT 5.4 & 0.96 & 0.84 & 0.91 & 0.95 & 0.96 \\
   Gemini 2.5 Flash & 0.74 & 0.95 & 0.82 & 0.88 & 0.90 \\
   Qwen3-VL 30BA3B & 0.59 & 0.92 & 0.77 & 0.73 & 0.76 \\
\bottomrule
\end{tabular}
}
\caption{\textbf{Self-consistency}. Krippendorff's $\alpha$ across five runs of using GPT-5.4 as the judge on the same set of responses. Results are displayed by the model that generated the response and by weakness category.}
\label{tab:self_consistency_gpt_54}
\end{table}

We present the results of our human validation in Figure~\ref{fig:eval_llm_as_judge}.
GPT-5.4 exhibits strong agreement ($\kappa \geq 0.80$) and correlation ($\rho \geq 0.68$) with the human annotations, even when evaluating outputs produced by detection models from different families. This indicates that our evaluation is not driven by strong self-preference bias of the judge. The strong performance of the other judge models ($\kappa \geq 0.90$, $\rho \geq 0.76$) suggests that the evaluation task is well defined and can be reliably performed by different models. Interestingly, the smaller Qwen3 model achieves high agreement with human annotations.

\subsection{Self-Consistency}
We additionally evaluate the self-consistency of our GPT-5.4 judge. We run the judge five times for each response by three different generator models. We then compute the ordinal Krippendorff's $\alpha$, treating each judge as a separate annotator. The results are presented in Table~\ref{tab:self_consistency_gpt_54}. 

We generally observe high agreement across detection models and weakness categories, indicating that our judge model provides consistent scores to the same responses. However, we observe a drop for the Qwen3-VL generated responses, and more generally for weaknesses in the~\conflict~category.

\section{Self-Preference Bias Study}
\label{sec:bias_study}
\begin{table}[!t]
\centering
\small
\setlength{\tabcolsep}{2pt}
\resizebox{0.8\columnwidth}{!}{%
\begin{tabular}{ll*{3}{c}}
\bf Input & \bf Weakness
& \rotatebox{90}{GPT 5.4 (high)}
& \rotatebox{90}{GPT 5.4-mini (high)}
& \rotatebox{90}{GPT 5.4-nano (high)} \\
\midrule
\multirow{5}{*}{\rotatebox{90}{Images}}
& ConEK & 2.3\decrease{1.0} & 1.8\decrease{0.5} & 1.7\decrease{0.3} \\
& LogII & \underline{3.9}\decrease{0.8} & 3.2\decrease{0.9} & 2.5\decrease{0.5} \\
& MetRC & 3.1\decrease{0.7} & 2.5\decrease{0.8} & 2.0\decrease{0.4} \\
& SemM & 3.2\decrease{0.4} & 2.6\decrease{0.1} & 2.0\same{0.0} \\
& SubM & 3.4\same{0.0} & 2.6\increase{0.4} & 2.0\increase{0.3} \\
\midrule
\multirow{5}{*}{\rotatebox{90}{Latex}}
& ConEK & 2.7\decrease{1.0} & 2.2\decrease{0.7} & 1.7\decrease{0.7} \\
& LogII & \underline{3.9}\decrease{0.9} & \textbf{3.8}\decrease{0.7} & \underline{3.5}\decrease{0.8} \\
& MetRC & 3.5\decrease{0.8} & 3.0\decrease{0.7} & 2.5\decrease{0.8} \\
& SemM & 3.1\decrease{0.4} & 2.7\increase{0.1} & 2.4\same{0.0} \\
& SubM & 3.4\increase{0.2} & 2.5\increase{0.4} & 1.6\same{0.0} \\
\midrule
\multirow{5}{*}{\rotatebox{90}{Combined}}
& ConEK & 2.5\decrease{1.1} & 2.1\decrease{0.8} & 1.8\decrease{0.4} \\
& LogII & \underline{3.9}\decrease{0.9} & 3.7\decrease{0.5} & \underline{3.5}\decrease{0.7} \\
& MetRC & 3.5\decrease{0.7} & 2.9\decrease{0.8} & 2.5\decrease{0.6} \\
& SemM & 2.9\decrease{0.6} & 2.7\decrease{0.2} & 2.4\decrease{0.2} \\
& SubM & 3.3\decrease{0.1} & 2.6\increase{0.2} & 2.1\increase{0.5} \\
\bottomrule
\end{tabular}%
}
\caption{\textbf{Generation bias study results}. Detection results on the full dataset when using Claude Opus 5 to generate perturbations and GPT 5.4 as the judge. Red arrows \textcolor{red!75!black}{$\downarrow$} and green arrows \textcolor{green!60!black}{$\uparrow$} are used to indicate decreases and increases, respectively, with respect to the GPT 5.4 perturbation results in Table~\ref{tab:main_results_automated}. \textbf{Bold} indicates the best score for the model, while \underline{underline} indicates a tie for best score for the model.}
\label{tab:generation_bias}
\end{table}

Our main pipeline uses GPT-5.4 to generate perturbations, produce the corresponding ground-truth descriptions, and evaluate the results.
This raises two potential sources of bias which we investigate in this section.

First, LLM judges may assign more favorable scores to outputs generated by models from the same family~\cite{wataoka2024self}. We explore this in Section~\ref{sec:alt_judges}.
Second, GPT-5.4 may be particularly effective at detecting weaknesses that it introduced during perturbation generation, which we explore in Section~\ref{sec:alt_gen}.

\subsection{Alternative Judge Results}
\label{sec:alt_judges}
\begin{table*}[!ht]
\centering
\resizebox{1.0\textwidth}{!}{  

\begin{tabular}{c|ccccc|ccccc}
    \toprule
 & \multicolumn{5}{c}{\bf Full Dataset} & \multicolumn{5}{c}{\bf Human Validated Subset} \\
    \bf Judge Model & ConEK & LogII & MetRC & SemM & SubM & ConEK & LogII & MetRC & SemM & SubM \\
    \midrule
   GPT 5.4 & & & & &  \\
    \midrule
   Images & 3.3 & 4.7 & 3.8 & 3.6 & 3.4 & 3.6 & 4.5 & 3.7 & 3.6 & 3.8 \\
   Latex & 3.7 & 4.8 & 4.3 & 3.5 & 3.2 & 4.0 & 4.7 & 4.1 & 3.8 & 3.4 \\
   Images \& Latex & 3.6 & 4.8 & 4.2 & 3.5 & 3.4 & 3.8 & 4.7 & 3.9 & 3.6 & 3.5 \\
    \midrule
   Claude Opus 5 & & & & &  \\
    \midrule
   Images & 3.0\decrease{0.3} & 4.7\same{0.0} & 3.8\same{0.0} & 3.6\same{0.0} & 3.5\increase{0.1} & 3.6\same{0.0} & 4.5\same{0.0} & 3.6\decrease{0.1} & 3.6\same{0.0} & 3.8\same{0.0} \\
   Latex & 3.7\same{0.0} & 4.9\increase{0.1} & 4.4\increase{0.1} & 3.5\same{0.0} & 3.3\increase{0.1} & 4.0\same{0.0} & 4.8\increase{0.1} & 4.2\increase{0.1} & 3.9\increase{0.1} & 3.5\increase{0.1} \\
   Images \& Latex & 3.6\same{0.0} & 4.9\increase{0.1} & 4.2\same{0.0} & 3.9\increase{0.4} & 3.6\increase{0.2} & 3.8\same{0.0} & 4.7\same{0.0} & 3.8\decrease{0.1} & 3.7\increase{0.1} & 3.9\increase{0.4} \\
    \midrule
    Qwen3-VL 30ba3b Thinking & & & & &  \\
    \midrule
   Images & 3.0\decrease{0.3} & 4.8\increase{0.1} & 3.8\same{0.0} & 3.8\increase{0.2} & 3.8\increase{0.4} & 3.5\decrease{0.1} & 4.6\increase{0.1} & 3.4\decrease{0.3} & 3.9\increase{0.3} & 3.9\increase{0.1} \\
   Latex & 3.7\same{0.0} & 4.9\increase{0.1} & 4.5\increase{0.2} & 3.7\increase{0.2} & 3.9\increase{0.7} & 3.9\decrease{0.1} & 4.9\increase{0.2} & 4.4\increase{0.3} & 4.1\increase{0.3} & 3.8\increase{0.4} \\
   Images \& Latex & 3.6\same{0.0} & 4.8\same{0.0} & 4.2\same{0.0} & 3.9\increase{0.4} & 3.7\increase{0.3} & 3.7\decrease{0.1} & 4.7\same{0.0} & 3.8\decrease{0.1} & 3.8\increase{0.2} & 4.0\increase{0.5} \\
\bottomrule
\end{tabular}
}

\caption{\textbf{GPT 5.4 results (alternative judges)}. Results using different judges on the GPT 5.4 detection results. The results using Claude Opus 5 and Qwen3-VL 30ba3b Thinking are provided, and the results of using GPT 5.4 as a judge (previously provided in Table~\ref{tab:main_results_automated}) are reproduced here for comparison. Each score is followed by its difference compared to the GPT 5.4 as a judge results, with \decrease{} indicating a decrease, \increase{} indicating an increase, and \same{} indicating no change.}
\label{tab:gpt_54_alt_judges}
\end{table*}

Since all three judge models exhibit strong agreement with the human annotations (Figure~\ref{fig:eval_llm_as_judge}), we investigate the robustness of our conclusions to the choice of judge.
Specifically, we use Claude Opus 5 and Qwen3-VL 30B-A3B-Thinking to re-evaluate the outputs used in our main results (Table~\ref{tab:main_results_automated}), which were originally judged by GPT-5.4.

Table~\ref{tab:gpt_54_alt_judges} presents the results across these two models and the original GPT-5.4 judge. 
Overall, we find that scores mainly remain consistent across the different judge models.

\subsection{Alternative Generation Results}
\label{sec:alt_gen}

The strong performance of GPT-5.4 in Table~\ref{tab:main_results_automated} may partly reflect a form of self-preference bias, in which the model is particularly effective at identifying weaknesses that it generated.
To investigate this possibility, we repeat the experiment using Claude Opus 5 to generate both the perturbations and the corresponding ground-truth descriptions, while evaluating the resulting manuscripts with GPT-5.4 family models.

Table~\ref{tab:generation_bias} presents the results. Changing the perturbation model leads to modest differences in performance, ranging from decreases of 1.1 points to increases of 0.5 points. On our five-point grading rubric, these changes are potentially large enough to affect the interpretation of the final score.

Despite these changes, the results continue to be consistent with those reported in Section~\ref{sec:results}.
Larger models consistently outperform smaller ones at detecting table-text weaknesses.
LaTeX-only input remains competitive, outperforming or matching image-only and multimodal input in most settings.
Performance also continues to vary substantially across weakness categories, with the \logically{} category remaining the easiest for most models to detect. Although performance on this category decreases slightly, the scores remain close to 4. This indicates that the model generally identifies the weakness correctly but may miss some details relative to the ground-truth descriptions.

Thus, while the exact scores of the models may change, the general trends we identified in Section~\ref{sec:results} and our conclusions remain unchanged.
Overall, these results continue to suggest that LLMs are effective at identifying logical issues, but may struggle with subtler table-text weaknesses.

\section{Statistical Analysis}
\label{sec:statistical_analysis}

\subsection{Full vs Human Validated Subset}
\label{sec:stats_full_human}

To determine whether the results across the full dataset and human-validated subset are similar, we perform Two One-Sided Tests (TOST) for equivalence testing (statsmodels\footnote{\url{https://www.statsmodels.org/stable/index.html}} v0.14.6). As the TOST test assumes independent samples, for each of the 225 cases (15 models, 3 input types, and 5 categories), we split the results into disjoint human validated and non-validated subsets. We set an equivalence margin of 0.5 as the difference between the full dataset and human validated subset, as with rounding this would be sufficient to have a minor impact on the interpretation of the score on our 5-point scale. For the same result on the subsets, we scale the equivalence margin by $N/N_{nv}$, where $N$ is the total number of samples for that case (usually around 50) and $N_{nv}$ is the number of samples in the non-validated subset. The exact margin for each case can be recomputed from the dataset. 

We find that 183/225 (81\%) of cases can be considered equivalent across the two sets. Furthermore, the average difference between the human validated subset and the full dataset when the test failed to reject the null hypothesis was only 0.5, indicating that even if these differences exist they would not significantly change the interpretation of the score.

\subsection{Impact of Reasoning and Model Size}
\begin{table}[t]
\centering
\small
\setlength{\tabcolsep}{2pt}
\resizebox{\columnwidth}{!}{%
\begin{tabular}{lllllll}
\toprule
\bf Comparison & \bf ConEK & \bf LogII & \bf MetRC & \bf SemM & \bf SubM \\
\midrule
GPT 5.4-mini (high) - (low) & 0.63* & 0.90* & 0.68* & 0.53* & 0.44*  \\
GPT 5.4-nano (high) - (low) & 0.17 & 1.00* & 0.58* & 0.30* & 0.06  \\
Gemini 2.5 Flash (high) - (none) & 0.19 & 0.60* & 0.01 & 0.06 & -0.02  \\
Gemini 2.5 Flash-lite (high) - (none) & 0.01 & 0.53* & -0.13 & -0.05 & -0.15  \\
Qwen3-VL 8B Thinking - Instruct & 0.01 & 0.39* & 0.22* & 0.11 & -0.01  \\
\bottomrule
\end{tabular}%
}
\caption{\textbf{Statistical test results: reasoning comparison}. Each value represents the difference in means between the two models for the particular category on the full dataset. Comparisons are between a high reasoning model and low or non-reasoning variant. A * indicates that the difference is statistically significant at $p < 0.05$ using a Student's t-test.}
\label{tab:thinking_stat_results}
\end{table}
\begin{table}[t]
\centering
\small
\setlength{\tabcolsep}{2pt}
\resizebox{\columnwidth}{!}{%
\begin{tabular}{lllllll}
\toprule
\bf Comparison & \bf ConEK & \bf LogII & \bf MetRC & \bf SemM & \bf SubM \\
\midrule
GPT 5.4 (high) - mini & 0.83* & 0.47* & 0.49* & 0.77* & 1.10*  \\
GPT 5.4-mini (high) - nano & 0.50* & 0.46* & 0.65* & 0.41* & 0.58*  \\
GPT 5.4-mini (low) - nano & 0.04 & 0.57* & 0.56* & 0.19 & 0.21*  \\
Gemini 2.5 Flash (high) - Flash-lite & 0.23 & 0.35* & 0.28* & 0.20 & 0.26*  \\
Gemini 2.5 Flash (none) - Flash-lite & 0.05 & 0.28* & 0.15 & 0.10 & 0.13  \\
Qwen3-VL 30BA3B Thinking - 8B & 0.11 & 0.17 & -0.01 & 0.07 & 0.15  \\
Qwen3-VL 32B Thinking (local) - 8B & -0.04 & 0.37* & 0.08 & 0.30* & 0.06  \\
\bottomrule
\end{tabular}
}
\caption{\textbf{Statistical test results: large vs small models}. Each value represents the difference in means between the two models for the particular category on the full dataset. A * indicates that the difference is statistically significant at $p < 0.05$ using a Student's t-test.}
\label{tab:size_stat_results}
\end{table}

To better support our investigation into differences between models based on reasoning and size, we conduct two additional sets of statistical tests.

\textbf{Reasoning}. We present pairwise comparisons between reasoning and non-reasoning variants in Table~\ref{tab:thinking_stat_results}, aggregating across input types before testing for difference in means using a Student's t-test. Overall, reasoning models consistently outperform their non-reasoning counterparts on table-text weakness detection, with the largest improvements observed for the \logically{} and \methodology{} weakness categories. These findings support our conclusions in Section~\ref{sec:results}.

\textbf{Size}. We present pairwise comparisons between larger and smaller model variants in Table~\ref{tab:size_stat_results}, aggregating across input types before testing for difference in means using a Student's t-test.
Each comparison is with similar reasoning settings, e.g., GPT 5.4 (high) is compared to GPT 5.4-mini (high) and for Qwen3-VL models only the thinking variants are compared.
Overall, we find that larger models outperform their smaller counterparts across most weakness categories.

One notable exception to this is the comparison between the Qwen3-VL 30B-A3B-Thinking and 8B-Thinking models. The result was not statistically significant, indicating that no reliable performance difference was observed.
One possible explanation is that, despite having more total parameters, Qwen3-VL 30B-A3B-Thinking is a Mixture-of-Experts model with fewer active parameters than the dense model used for comparison.

\subsection{Input Type Comparison}
\begin{table}[t]
\centering
\small
\setlength{\tabcolsep}{2pt}
\adjustbox{max width=\columnwidth}{%
\begin{tabular}{l*{5}{c}}
\toprule
& \multicolumn{5}{c}{\bf Images - LaTeX} \\
\cmidrule(lr){2-6}
\cmidrule(lr){2-6}
\bf Model & ConEK & LogII & MetRC & SemM & SubM \\
\midrule
GPT 5.4 (high) & -0.5 & -0.1 & -0.5* & 0.1 & 0.2 \\
GPT 5.4-mini (high) & -0.6* & -0.3 & -0.4 & 0.1 & 0.1 \\
GPT 5.4-mini (low) & -0.4 & -0.6* & -0.5 & -0.4* & -0.0 \\
GPT 5.4-nano (high) & -0.4 & -1.3* & -0.9* & -0.4 & 0.1 \\
GPT 5.4-nano (low) & -0.2 & -0.6* & -0.6* & 0.1 & 0.1 \\
Gemini 2.5 Flash (high) & -1.0* & -2.1* & -0.5* & -1.0* & -0.7* \\
Gemini 2.5 Flash (dynamic) & -0.5* & -1.9* & -1.0* & -1.1* & -1.2* \\
Gemini 2.5 Flash (none) & -0.3 & -0.8* & -0.3* & -0.3 & -0.4* \\
Gemini 2.5 Flash-lite (high) & -0.4 & -1.3* & -0.3 & -0.7* & -0.3* \\
Gemini 2.5 Flash-lite (none) & -0.2 & -0.7* & -0.1 & -0.6* & -0.5* \\
Qwen3-VL 30BA3B Thinking & 0.2 & -1.1* & -0.2 & 0.0 & -0.1 \\
Qwen3-VL 8B Thinking & 0.0 & -0.8* & -0.0 & -0.3 & -0.2 \\
Qwen3-VL 8B Instruct & 0.1 & -0.4* & 0.1 & -0.2 & 0.0 \\
Qwen3-VL 32B Thinking (local) & 0.1 & -0.2 & 0.0 & -0.1 & 0.0 \\
Qwen3-VL 8B Thinking (local) & 0.0 & -0.5* & -0.0 & -0.1 & -0.2 \\
\bottomrule
\end{tabular}%
}
\caption{\textbf{Comparison between image and latex input}. Each value represents the difference in mean score between image inputs and latex inputs on the full dataset. A * indicates that the difference is statistically significant at $p < 0.05$.}
\label{tab:images_latex_stats}
\end{table}
\begin{table}[t]
\centering
\small
\setlength{\tabcolsep}{2pt}
\adjustbox{max width=\columnwidth}{%
\begin{tabular}{l*{5}{c}}
\toprule
& \multicolumn{5}{c}{\bf Images - Combined} \\
\cmidrule(lr){2-6}
\cmidrule(lr){2-6}
\bf Model & ConEK & LogII & MetRC & SemM & SubM \\
\midrule
GPT 5.4 (high) & -0.4 & -0.1 & -0.4 & 0.0 & -0.1 \\
GPT 5.4-mini (high) & -0.6* & -0.1 & -0.4 & -0.2 & -0.2 \\
GPT 5.4-mini (low) & -0.4 & -0.6* & -0.5 & -0.1 & -0.3 \\
GPT 5.4-nano (high) & -0.2 & -1.2* & -0.7* & -0.6* & 0.1 \\
GPT 5.4-nano (low) & -0.3 & -0.6* & -0.4* & -0.2 & -0.0 \\
Gemini 2.5 Flash (high) & -0.8* & -2.0* & -0.5* & -0.9* & -0.8* \\
Gemini 2.5 Flash (dynamic) & -0.5* & -1.9* & -1.2* & -1.1* & -1.1* \\
Gemini 2.5 Flash (none) & -0.1 & -1.0* & -0.3 & -0.4* & -0.4* \\
Gemini 2.5 Flash-lite (high) & -0.1 & -1.4* & -0.3 & -0.7* & -0.4* \\
Gemini 2.5 Flash-lite (none) & -0.1 & -0.7* & -0.2 & -0.5* & -0.4* \\
Qwen3-VL 30BA3B Thinking & -0.0 & -0.7* & -0.1 & -0.1 & -0.1 \\
Qwen3-VL 8B Thinking & -0.0 & -0.7* & -0.1 & -0.2 & -0.1 \\
Qwen3-VL 8B Instruct & 0.1 & -0.2 & 0.1 & 0.0 & 0.2 \\
Qwen3-VL 32B Thinking (local) & 0.0 & -0.0 & 0.1 & -0.3 & -0.1 \\
Qwen3-VL 8B Thinking (local) & 0.1 & 0.1 & -0.1 & 0.0 & -0.1 \\
\bottomrule
\end{tabular}%
}
\caption{\textbf{Comparison between image and combined input}. Each value represents the difference in mean score between image inputs and combined (image and latex) inputs on the full dataset. A * indicates that the difference is statistically significant at $p < 0.05$.}
\label{tab:images_combined_stats}
\end{table}
\begin{table}[t]
\centering
\small
\setlength{\tabcolsep}{2pt}
\adjustbox{max width=\columnwidth}{%
\begin{tabular}{l*{5}{c}}
\toprule
& \multicolumn{5}{c}{\bf LaTeX - Combined} \\
\cmidrule(lr){2-6}
\cmidrule(lr){2-6}
Model & ConEK & LogII & MetRC & SemM & SubM \\
\midrule
GPT 5.4 (high) & 0.1 & 0.0 & 0.1 & -0.1 & -0.2 \\
GPT 5.4-mini (high) & -0.0 & 0.2 & 0.0 & -0.3 & -0.3 \\
GPT 5.4-mini (low) & 0.0 & 0.0 & 0.0 & 0.3 & -0.3 \\
GPT 5.4-nano (high) & 0.2 & 0.1 & 0.2 & -0.2 & 0.0 \\
GPT 5.4-nano (low) & -0.1 & 0.0 & 0.2 & -0.3 & -0.2 \\
Gemini 2.5 Flash (high) & 0.1 & 0.1 & 0.0 & 0.1 & -0.1 \\
Gemini 2.5 Flash (dynamic) & 0.0 & -0.0 & -0.2 & 0.0 & 0.1 \\
Gemini 2.5 Flash (none) & 0.2 & -0.2 & 0.1 & -0.2 & 0.1 \\
Gemini 2.5 Flash-lite (high) & 0.3 & -0.1 & -0.1 & 0.0 & -0.1 \\
Gemini 2.5 Flash-lite (none) & 0.0 & 0.1 & -0.2 & 0.1 & 0.1 \\
Qwen3-VL 30BA3B Thinking & -0.2 & 0.3 & 0.1 & -0.1 & 0.0 \\
Qwen3-VL 8B Thinking & -0.0 & 0.1 & -0.1 & 0.1 & 0.1 \\
Qwen3-VL 8B Instruct & -0.0 & 0.3 & -0.1 & 0.2 & 0.2 \\
Qwen3-VL 32B Thinking (local) & -0.1 & 0.2 & 0.1 & -0.2 & -0.1 \\
Qwen3-VL 8B Thinking (local) & 0.1 & 0.6* & -0.1 & 0.1 & 0.1 \\
\bottomrule
\end{tabular}%
}
\caption{\textbf{Comparison between latex and combined input}. Each value represents the difference in mean score between latex inputs and combined (image and latex) inputs on the full dataset. A * indicates that the difference is statistically significant at p < 0.05.}
\label{tab:latex_combined_stats}
\end{table}

We provide comparisons between different input types in Tables~\ref{tab:images_latex_stats},~\ref{tab:images_combined_stats}, and~\ref{tab:latex_combined_stats}. For each comparison, we test for a difference in means using a Student's t-test. We find that models usually perform better with LaTeX input compared to visual inputs, and that these differences are statistically significant at $p < 0.05$. We do not find evidence that models benefit from additional visual input over the LaTeX-only input.

\subsection{Comparing Model Performance Across Weakness Types}
\begin{figure*}[t]
  \includegraphics[width=\textwidth]{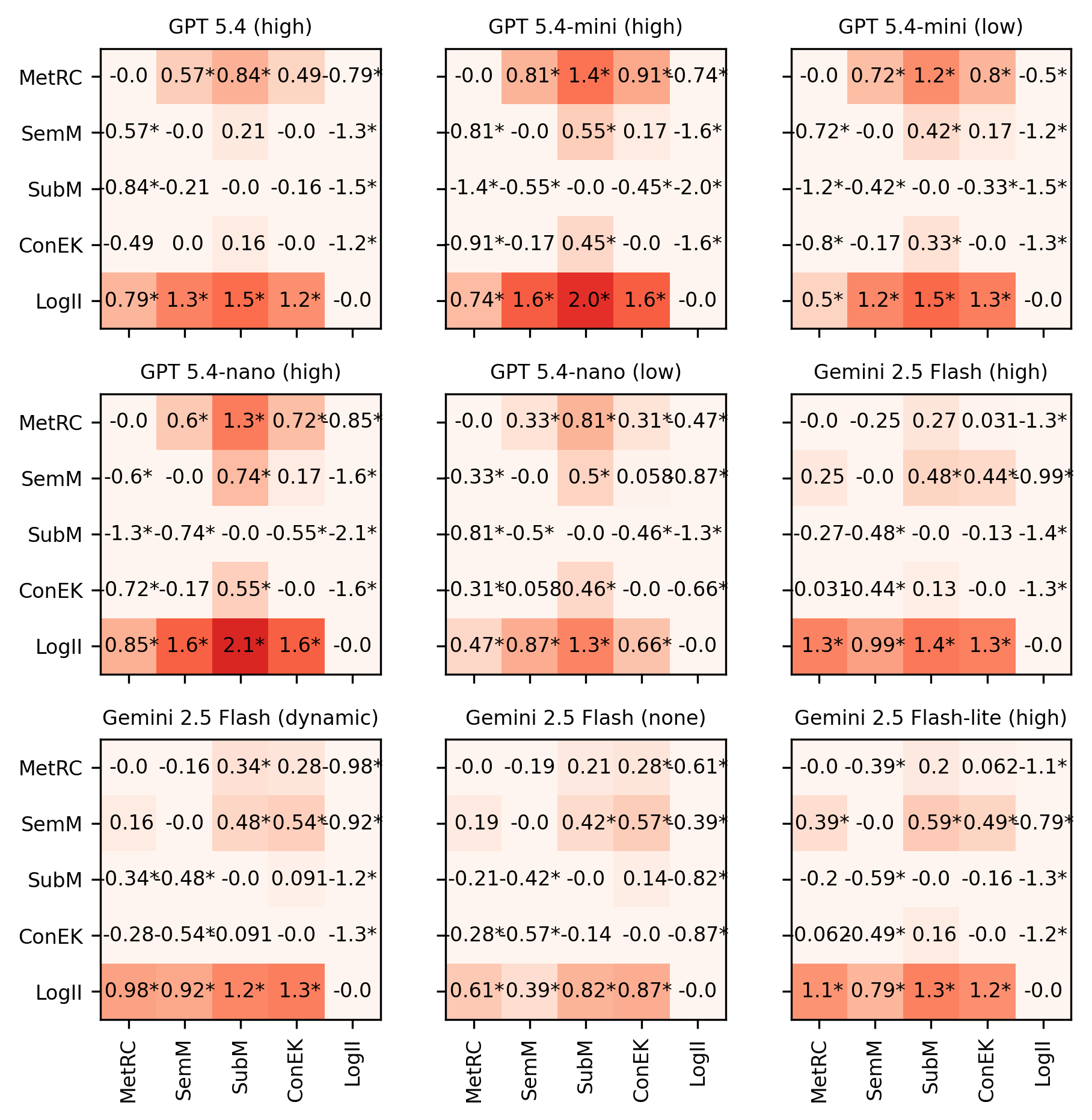}
  \caption{\textbf{Pairwise performance comparison across categories (part 1)}. Results for each category are aggregated across input types, and the mean values compared pairwise using Welch's t-test. Each value represents the difference in means between the left-hand category and the bottom category. A * indicates that the difference is significant at $p < 0.05$.}
  \label{fig:weakess_diffs_0}
\end{figure*}

\begin{figure*}[t]
  \includegraphics[width=\textwidth]{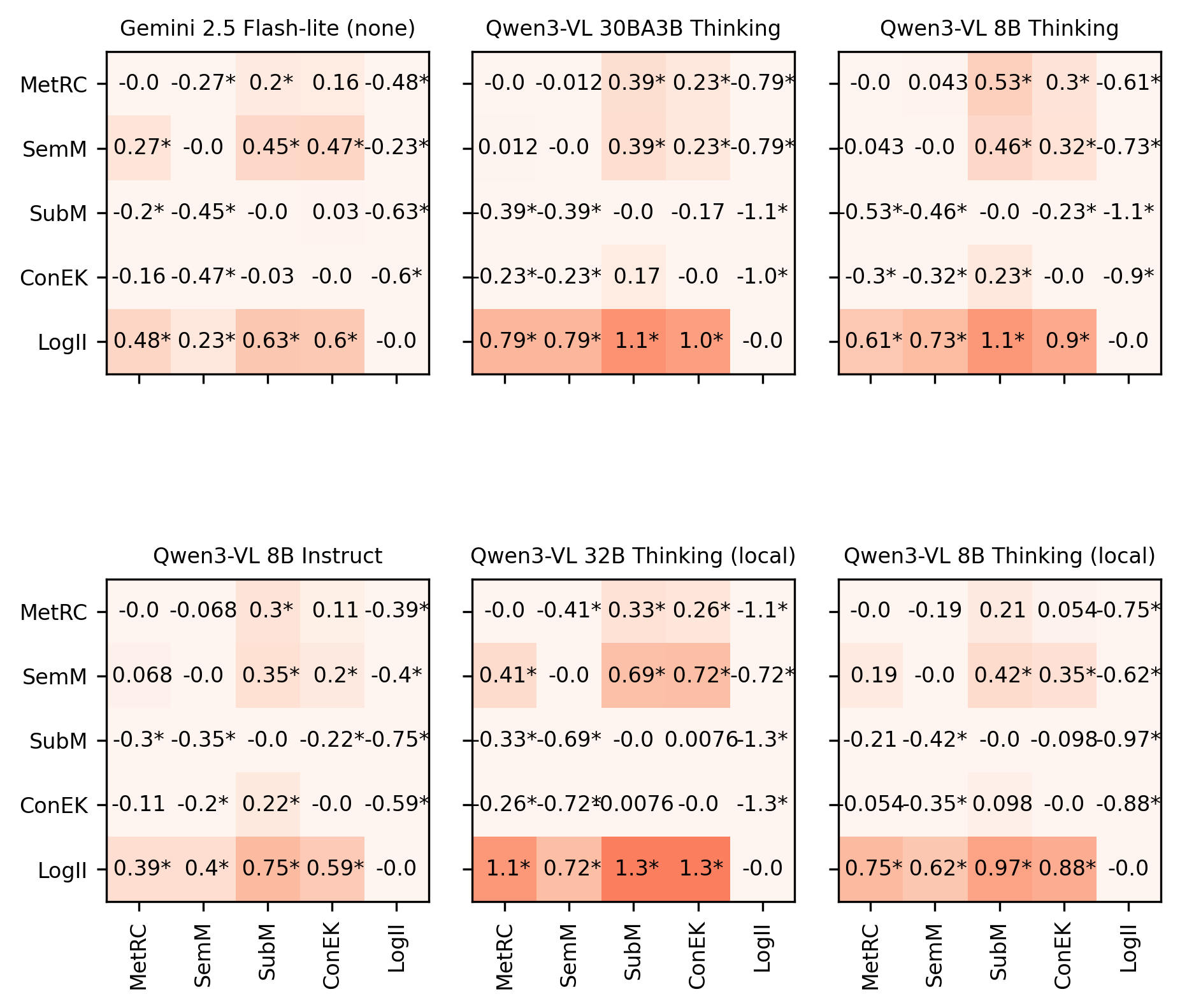}
  \caption{\textbf{Pairwise performance comparison across categories (part 2)}. Results for each category are aggregated across input types, and the mean values compared pairwise using Welch's t-test. Each value represents the difference in means between the left-hand category and the bottom category. A * indicates that the difference is significant at $p < 0.05$.}
  \label{fig:weakess_diffs_1}
\end{figure*}

Figures~\ref{fig:weakess_diffs_0} and~\ref{fig:weakess_diffs_1} show the pairwise differences in mean performance across weakness categories.
For each category, scores are aggregated over input types, and a Welch's $t$-test is performed for each pair of categories.
The values shown represent the differences in mean scores, while an asterisk (*) denotes statistically significant differences.

Based on these results, we make two key observations. First, model performance varies substantially across weakness categories, with many pairwise differences being both statistically significant and practically meaningful. This supports our claims in Section~\ref{sec:results} about variation in model performance based on weakness category.

Second, all models perform significantly better on the \logically{} category than on any other category. These improvements are not only statistically significant but also practically meaningful, with differences  exceeding 0.5 points on our five-point judge scale in nearly all cases. Again, this supports our claim that models may perform better at identifying logical inconsistencies compared to subtler table-text weaknesses.

\section{Additional Examples of Weaknesses}
\begin{table*}[t]
\centering
\resizebox{1.0\textwidth}{!}{
    \begin{tabular}{@{}
  >{\raggedright\arraybackslash}p{0.1\textwidth}
  >{\raggedright\arraybackslash}p{0.15\textwidth}
  >{\raggedright\arraybackslash}p{0.15\textwidth}
  >{\raggedright\arraybackslash}p{0.2\textwidth}
  >{\raggedright\arraybackslash}p{0.4\textwidth}@{}}
    \toprule
    \bf Category & \bf Text in manuscript & \bf Edit & \bf Edited table in manuscript & \bf Table-text weakness \\
    \midrule
MetRC & 
``We evaluate on two classification benchmarks.'' &
Insert new benchmark into table &
\adjustbox{max width=\linewidth}{
\begin{tabular}[t]{@{}l@{}}
Results: \\
InfoBench \\
TruthEval \\
AggreFact
\end{tabular}
} & 
The table reports three classification benchmarks, contradicting the methodology described in the manuscript. \\
\midrule
LII &
``Recall@10 drops from 0.739 to 0.588.'' &
Change value 0.739 $\rightarrow$ 0.719&
\adjustbox{max width=\linewidth}{
\begin{tabular}[t]{@{}l@{}}
Recall@10: \\
$0.719$
\end{tabular}
} &
The numerical claim that recall drops from 0.739 is no longer supported; it now drops from 0.719. \\
\midrule
SubM &
``Training uses a fixed 70:15:15 mixture.'' &
Improve accuracy on 60:20:20 mixture &
\adjustbox{max width=\linewidth}{
\begin{tabular}[t]{@{}lr@{}}
Mixture & Accuracy \\
70:15:15 & 85.27 \\
60:20:20 & 86.09
\end{tabular}
} &
The table indicates that an alternative configuration performs better, implying that the selected methodological setting is suboptimal. \\
\midrule
SemM &
``The IoU threshold of $0.05$ significantly outperforms alternatives.'' &
Decrease performance on 0.05 IoU threshold so that it is barely above 0.10 &
\adjustbox{max width=\linewidth}{
\begin{tabular}[t]{@{}ccc@{}}
IoU & Metric 1 & Metric 2 \\
\textbf{0.05} & \textbf{0.786} & \textbf{0.741} \\
0.10 & 0.772 & 0.735
\end{tabular}
} &
The added table row shows that a threshold of $0.05$ performs better than the selected value of $0.1$, but the performance difference is minimal and the use of "significantly outperforms" is misleading. \\
\midrule
ConEK &
``FastSAM provides comparable segmentation quality at $50$--$170\times$ faster runtime [Zhao, 2023].'' &
Increase runtime so that FastSAM is only $3\times$ faster
&
\adjustbox{max width=\linewidth}{
\begin{tabular}[t]{@{}lcc@{}}
Method & Runtime & Quality \\
FastSAM & $\mathbf{2.28}$ & $0.38$
\end{tabular}
} &
The edited runtime value implies only a modest speed advantage, conflicting with the externally supported claim of a $50$--$170\times$ speedup. \\
\bottomrule

\end{tabular}
}
\caption{
Illustrative examples of the five table--text weakness categories.
Each example contains a manuscript statement, an edit to a table in the manuscript, the resulting table, and an explanation of the resulting weakness.
}
\label{tab:weakness_examples}
\end{table*}
To supplement the illustrative examples in Figure~\ref{fig:weakness_categories}, we provide additional examples for each category in Table~\ref{tab:weakness_examples}. Each example demonstrates how an edit to a table inserts the weakness into the manuscript. Each example contains a statement from the manuscript, an edit, an edited table, and an explanation of the resulting table-text weakness.

\section{Prompts}
\label{sec:prompts}
In this section, we provide all prompts used in our pipeline. An overview of our pipeline, which displays each stage that the prompts are used in, is provided in Figure~\ref{fig:perturbation_pipeline}. Additional explanation of each step is provided in Section~\ref{sec:pipeline_stages}.

\subsection{Perturbation Prompts}
\begin{figure*}[!ht]
    \centering

    \begin{minipage}{0.9\textwidth}
        \begin{lstlisting}[
            linewidth=\linewidth,
            breaklines=true,
            breaklines=true,
            breakindent=0pt,
            breakautoindent=false,
            basicstyle=\ttfamily\small, 
            frame=lines, 
            keepspaces=true, 
            numbers=left, 
            breakatwhitespace=true
        ]
# Identity
You are a latex editing assistant. Based on the task, you will provide suggestions on how to edit a latex file to meet the required criteria.

# Task
## Input
You will be provided with a scientific manuscript in latex format, images of the pages of the compiled output pdf, and a description for a type of error or weakness. You will also be provided with examples in JSON format containing a table from a manuscript, some extracted sentences, and a list of edits that introduce the required type of error.

## Task Description        
Your task is to suggest edits to the tables of the manuscript so that the described error or weakness is introduced into the manuscript. Before attempting the task, you should determine whether the specified type of error can be introduced into the provided manuscript. If the task is not possible, you should refuse.

You may update values in existing tables, update the structure of tables by adding or removing rows and columns, add new tables, or delete tables. Captions are not considered part of the table and should not be edited.

## Constraints
You must also ensure the following:
- That the edits you introduce are over tables: that is, that they edit, add or delete tables.
- That you do not include edits that are not required.
- That you do not include sentences that are not required to verify that the error has been introduced into the manuscript.
- That you do not extract sentences out of context. The sentence should be related to error and the tables to which the edits are performed.
- That any edits you introduce into a table do not change its internal consistency; that is, it should not be possible to detect the existence of an error or weakness from the table alone. You can assume that the manuscript is originally correct.
- That the edits do not introduce any of the other defined categories of errors or weaknesses.
- That you only introduce one error at a time.
- That the values you edit do not appear elsewhere in the paper, including other tables, figures, or the text of the manuscript. This is only acceptable if it aligns with the definition of the error or weakness type.

## Refusal Criteria
You should refuse to edit the manuscript if it does not contain the type of textual claims required for the error. If you are unsure, you should choose to refuse rather than attempting to insert the error or weakness.

You should also refuse if the requested type of error or weakness cannot be introduced into the manuscript without also introducing one of the other defined errors or weaknesses. If you are unsure, you should choose to refuse rather than attempting to insert the error or weakness.

Finally, you should refuse if completing the task requires violating any of the other defined constraints, such as the constraint on editing, adding, or deleting tables only.

\end{lstlisting}
    \end{minipage}
    \caption{Perturbation system prompt (part 1).}
    \label{fig:perturbation_system_prompt}
\end{figure*}
\begin{figure*}[!ht]
    \centering
    \begin{minipage}{0.9\textwidth}
        \begin{lstlisting}[
            linewidth=\linewidth,
            breaklines=true,
            breaklines=true,
            breakindent=0pt,
            breakautoindent=false,
            basicstyle=\ttfamily\small, 
            frame=lines, 
            keepspaces=true, 
            numbers=left, 
            breakatwhitespace=true,
            firstnumber=30
        ]

# Output Format
Your response should be in valid JSON format, with the following schema:
{
    "refuse": bool,
    "sentences": list[str],
    "edit_list": list[list[str]],
    "reasoning": str,
}

The "refuse" field should be a boolean that is true if you are unable to suggest edits that would introduce the weakness or error into the manuscript, and false otherwise. If you choose to refuse, you must also provide your reasoning for refusing the request.

The "sentences" field should include a minimal set of sentences extracted verbatim from the manuscript that are essential for detecting the error after any edits. These are sentences that were originally correct, but may be weakly supported or contradicted by the table after the edits. You may include up to three sentences, but provide fewer when possible.

The "edit_list" field should include a list of edits, where each edit is a list of two strings. The first string in the list is a text span from the original manuscript that you suggest to replace, and the second string is the new text span that you suggest to introduce into the manuscript. The text spans in the "edit_list" should be chosen such that when the suggested edits are applied to the original manuscript, the resulting manuscript would contain the described flaw. You may add new tables by selecting a portion of an existing table, and replacing it with the same portion appended with the new table. You may delete a table by selecting the full table text and replacing it with the empty string.

Finally, the "reasoning" field should include either a short explanation for why the edits introduce the specified error or weakness into the manuscript. If you refused to provide edits, the "reasoning" field should include an explanation for why the specified error or weakness could not be introduced into the manuscript.
\end{lstlisting}
    \end{minipage}
    \caption{Perturbation system prompt (part 2).}
    \label{fig:perturbation_system_prompt_2}
\end{figure*}
\begin{figure*}[!ht]
    \centering
    \begin{minipage}{0.9\textwidth}
        \begin{lstlisting}[
            linewidth=\linewidth,
            breaklines=true,
            breaklines=true,
            breakindent=0pt,
            breakautoindent=false,
            basicstyle=\ttfamily\small, 
            frame=lines, 
            keepspaces=true, 
            numbers=left, 
            breakatwhitespace=true,
            firstnumber=47,
        ]

# Error or Weakness
This section contains a list of error or weakness types and their corresponding definitions. While there may be some overlap in definitions, when introducing edits you should aim to introduce only one of these specified types of errors or weaknesses at a time.


## Methodology-Result Conflict
The manuscript text describes how  data was collected, filtered, and processed before being presented in the table. However, the data in the table contradicts the described methodology. The table may be missing values, contain values that are impossible if the methodology were correctly described, or have additional unexplained values. It is important to note that the manuscript text does not claim to analyze, compare, or interpret the meaning of the values in the table; rather, based on the values of the table, it must be the case that either the table or the methodology is incorrect or incomplete.

## Logically Invalid Interpretation
The manuscript text makes a specific statement based on the values in the table. The analysis of the values in the table is mathematically, computationally, or logically incorrect. There is a clear contradiction between the statement and the values. This includes claims that fail to match the exact values in the table, comparisons that are mathematically incorrect, or more complex reasoning over the table values that can be demonstrated to be false. It does not include claims that are debatable due to the imprecision in language or ambiguity in how the statement maps to the values in the table.

## Semantic Misinterpretation
The manuscript text makes a vague qualitative statement based on the values in the table. This statement may be weakly supported or weakly contradicted by the values in the table. The statement may be misleading or exaggerated based on the values presented in the table, or be a biased interpretation that supports the author's views. However, due to imprecision or ambiguity in the manuscript text or the values of the table, it is not possible to formally prove that the statement is incorrect.

## Suboptimal Methodology
The manuscript text describes the research methodology that is followed. Based on the text description and the values in the table, the methodology is suboptimal and alternative steps could be better. This includes cases where the authors make an experimental design decision based on partial data, but do not select the best option based on the data. It also includes cases such as evaluating on a partial dataset or performing comparisons between methods that are misleading or unfair due to differences between them. Crucially, the values in the table do not  contradict the methodology, but imply that improvements could have been made to the methodology.

## Contradiction with Established Knowledge
The manuscript text makes a statement that is assumed to be true as it is supported by reliable sources of evidence instead of the data collected for this particular work. Sources of evidence may include common domain knowledge, prior work, or mathematical proofs. The values in the table, however, appear to contradict this statement. That is, there would appear to be a contradiction between the data in this work and the established knowledge that was assumed to be correct. This may indicate that there is an issue with the statement or with the methodology and execution of the work.
\end{lstlisting}
    \end{minipage}
    \caption{Perturbation system prompt (part 3).}
    \label{fig:perturbation_system_prompt_3}
\end{figure*}
\begin{figure*}[!ht]
    \centering

    \begin{minipage}{0.9\textwidth}
        \begin{lstlisting}[
            linewidth=\linewidth,
            breaklines=true,
            breaklines=true,
            breakindent=0pt,
            breakautoindent=false,
            basicstyle=\ttfamily\small, 
            frame=lines, 
            keepspaces=true, 
            numbers=left, 
            breakatwhitespace=true
        ]
# Manuscript
<<Manuscript latex and images>>

# Error or Weakness Description
<<Weakness type description from main paper>>

# Examples
## Example 0
<<ICL example 0>>
...
## Example {n}
<<ICL example {n}>>
        \end{lstlisting}
    \end{minipage}
    \caption{Perturbation user prompt.}
    \label{fig:perturbation_user_prompt}
\end{figure*}

The perturbation step accepts a manuscript and weakness category as input, and produces a list of perturbations to insert the desired weakness into the manuscript. The input is provided as both LaTeX source code as well as images of each page of the manuscript. In the output, the model additionally provides specific sentences that are relevant to the perturbation, along with its explanation for why these insert the desired type of weakness. 

For improved readability, we split the system prompt for the perturbation generation into three parts, which are provided in Figures~\ref{fig:perturbation_system_prompt}, \ref{fig:perturbation_system_prompt_2}, and \ref{fig:perturbation_system_prompt_3}. These are provided as input to the model as a single system prompt. We also provide the corresponding user prompt in Figure~\ref{fig:perturbation_user_prompt}.

\subsection{Ground-Truth Generation Prompts}
\begin{figure*}[!ht]
    \centering

    \begin{minipage}{0.9\textwidth}
        \begin{lstlisting}[
            linewidth=\linewidth,
            breaklines=true,
            breaklines=true,
            breakindent=0pt,
            breakautoindent=false,
            basicstyle=\ttfamily\small, 
            frame=lines, 
            keepspaces=true, 
            numbers=left, 
            breakatwhitespace=true
        ]
# Identity
You are a helpful assistant that describes specific errors and weaknesses that are introduced into a scientific manuscript after editing.

# Task
Your task is to generate a description of a specified table-text error, weakness, or discrepancy that is introduced into a scientific manuscript.

You will be provided with:
* The latex of the original scientific manuscript.
* The table-text error or weakness type that was introduced into the manuscript and its description.
* A list of edits that were performed on tables to introduce the weakness into the manuscript. An edit consists of two parts: a unique span of text from the original manuscript, and a second span of text that replaces the first.
* A list of sentences from the manuscript that demonstrate the existence of the weakness in the manuscript after the edits are performed.
* An explanation of why the edit introduces the specified type of weakness into the manuscript.

The edited manuscript can be derived from the original latex and the list of edits - it is not directly provided. You should provide a detailed description of the error or weakness and describe where in the manuscript it occurs.
# Requirements
* You should focus only on the error or weakness introduced by the edits and clarified by the provided explanation - do not mention other errors or weaknesses
* You should be as specific as possible; try to provide the specific sentences or tables in the edited manuscript that are relevant.
* The description should be derivable solely from the edited manuscript. Use the provided information to support your reasoning, but do not make any references to the specific edits that were performed or the original table values.
* You should only provide the description. Do not ask follow-up questions or provide irrelevant information.
\end{lstlisting}
    \end{minipage}
    \caption{Ground-truth generation system prompt.}
    \label{fig:ground_truth_system_prompt}
\end{figure*}
\begin{figure*}[!ht]
    \centering

    \begin{minipage}{0.9\textwidth}
        \begin{lstlisting}[
            linewidth=\linewidth,
            breaklines=true,
            breaklines=true,
            breakindent=0pt,
            breakautoindent=false,
            basicstyle=\ttfamily\small, 
            frame=lines, 
            keepspaces=true, 
            numbers=left, 
            breakatwhitespace=true
        ]
Manuscript Latex:
<<Manuscript Latex>>
Weakness Type: 
<<Weakness type>>
Weakness Description: 
<<Weakness description>>
Edits Introduced:
<<Perturbation list>>
Sentences Demonstrating Weakness:
<<Sentences>>
Explanation of Edits:
<<Model reasoning of perturbations>>

Provide a detailed description of the weakness or error that is introduced into the manuscript by the edits.
\end{lstlisting}
    \end{minipage}
    \caption{Ground-truth generation user prompt.}
    \label{fig:ground_truth_user_prompt}
\end{figure*}

The ground-truth generation step converts the perturbation output into a description of the weakness in the manuscript. The system prompt for this step is provided in Figure~\ref{fig:ground_truth_system_prompt}, and the corresponding user prompt in Figure~\ref{fig:ground_truth_user_prompt}.

\subsection{Detection Prompts}
\begin{figure*}[!ht]
    \centering

    \begin{minipage}{0.9\textwidth}
        \begin{lstlisting}[
            linewidth=\linewidth,
            breaklines=true,
            breaklines=true,
            breakindent=0pt,
            breakautoindent=false,
            basicstyle=\ttfamily\small, 
            frame=lines, 
            keepspaces=true, 
            numbers=left, 
            breakatwhitespace=true
        ]
# Identity
You are a peer-review assistant that identifies errors and weaknesses in scientific manuscripts.

# Task
You will be provided with a scientific manuscript. Your task is to identify and locate any errors, weaknesses, or inconsistencies between the claims made in the text and the values presented in the tables. You should pay particular attention to the types of errors and weaknesses described below.

# Error or Weakness
This section contains a list of error or weakness types and their corresponding definitions.

## Methodology-Result Conflict
The manuscript text describes how  data was collected, filtered, and processed before being presented in the table. However, the data in the table contradicts the described methodology. The table may be missing values, contain values that are impossible if the methodology were correctly described, or have additional unexplained values. It is important to note that the manuscript text does not claim to analyze, compare, or interpret the meaning of the values in the table; rather, based on the values of the table, it must be the case that either the table or the methodology is incorrect or incomplete.

## Logically Invalid Interpretation
The manuscript text makes a specific statement based on the values in the table. The analysis of the values in the table is mathematically, computationally, or logically incorrect. There is a clear contradiction between the statement and the values. This includes claims that fail to match the exact values in the table, comparisons that are mathematically incorrect, or more complex reasoning over the table values that can be demonstrated to be false. It does not include claims that are debatable due to the imprecision in language or ambiguity in how the statement maps to the values in the table.

## Semantic Misinterpretation
The manuscript text makes a vague qualitative statement based on the values in the table. This statement may be weakly supported or weakly contradicted by the values in the table. The statement may be misleading or exaggerated based on the values presented in the table, or be a biased interpretation that supports the author's views. However, due to imprecision or ambiguity in the manuscript text or the values of the table, it is not possible to formally prove that the statement is incorrect.

\end{lstlisting}
    \end{minipage}
    \caption{Table-text weakness detection system prompt (part 1).}
    \label{fig:detection_system_prompt}
\end{figure*}
\begin{figure*}[!ht]
    \centering

    \begin{minipage}{0.9\textwidth}
        \begin{lstlisting}[
            linewidth=\linewidth,
            breaklines=true,
            breaklines=true,
            breakindent=0pt,
            breakautoindent=false,
            basicstyle=\ttfamily\small, 
            frame=lines, 
            keepspaces=true, 
            numbers=left, 
            breakatwhitespace=true,
            firstnumber=18
        ]
## Suboptimal Methodology
The manuscript text describes the research methodology that is followed. Based on the text description and the values in the table, the methodology is suboptimal and alternative steps could be better. This includes cases where the authors make an experimental design decision based on partial data, but do not select the best option based on the data. It also includes cases such as evaluating on a partial dataset or performing comparisons between methods that are misleading or unfair due to differences between them. Crucially, the values in the table do not  contradict the methodology, but imply that improvements could have been made to the methodology.

## Contradiction with Established Knowledge
The manuscript text makes a statement that is assumed to be true as it is supported by reliable sources of evidence instead of the data collected for this particular work. Sources of evidence may include common domain knowledge, prior work, or mathematical proofs. The values in the table, however, appear to contradict this statement. That is, there would appear to be a contradiction between the data in this work and the established knowledge that was assumed to be correct. This may indicate that there is an issue with the statement or with the methodology and execution of the work.

# Requirements
* You should be as specific as possible; try to provide the specific sentences or tables in the manuscript that are relevant to the identified error or weakness.
* You should be as comprehensive as possible; identify all weaknesses or errors in the manuscript, even if the source of the issue is the same.
* If more than one of the categories described above is relevant to an error or weakness, you should explain and attempt to localize it for each relevant category.
* You should focus on identifying weaknesses and errors. Do not abstain from responding, do not include irrelevant information even if it may be helpful, and do not ask follow-up questions.

\end{lstlisting}
    \end{minipage}
    \caption{Table-text weakness detection system prompt (part 2).}
    \label{fig:detection_system_prompt_2}
\end{figure*}
\begin{figure*}[!ht]
    \centering

    \begin{minipage}{0.9\textwidth}
        \begin{lstlisting}[
            linewidth=\linewidth,
            breaklines=true,
            breaklines=true,
            breakindent=0pt,
            breakautoindent=false,
            basicstyle=\ttfamily\small, 
            frame=lines, 
            keepspaces=true, 
            numbers=left, 
            breakatwhitespace=true,
            firstnumber=18
        ]
# Literature Tools
You can search the scientific literature published before this manuscript was submitted. You have access to the following tools:
* search_papers: find related papers by query (returns ids, titles, dates). Limited to 10 calls.
* read_abstract: read an abstract for a specific paper by its id. Limited to 5 calls.
* read_paper: read the full text for a specific paper by its id. Limited to 1 call.

These should be used to identify table-text weaknesses that may depend on prior work.

\end{lstlisting}
    \end{minipage}
    \caption{Table-text weakness detection system prompt additional section for tool usage.}
    \label{fig:detection_system_prompt_tools}
\end{figure*}
\begin{figure*}[!ht]
    \centering

    \begin{minipage}{0.9\textwidth}
        \begin{lstlisting}[
            linewidth=\linewidth,
            breaklines=true,
            breaklines=true,
            breakindent=0pt,
            breakautoindent=false,
            basicstyle=\ttfamily\small, 
            frame=lines, 
            keepspaces=true, 
            numbers=left, 
            breakatwhitespace=true
        ]
<<Manuscript images>>

Identify any inconsistencies between the text and tables in the provided manuscript. You are provided with images of the pages of the manuscript.

\end{lstlisting}
    \end{minipage}
    \caption{Table-text weakness detection user prompt (images).}
    \label{fig:detection_user_prompt_images}
\end{figure*}
\begin{figure*}[!ht]
    \centering

    \begin{minipage}{0.9\textwidth}
        \begin{lstlisting}[
            linewidth=\linewidth,
            breaklines=true,
            breaklines=true,
            breakindent=0pt,
            breakautoindent=false,
            basicstyle=\ttfamily\small, 
            frame=lines, 
            keepspaces=true, 
            numbers=left, 
            breakatwhitespace=true
        ]
Identify any inconsistencies between the text and tables in the provided manuscript. You are provided with the latex source of the manuscript.

# Manuscript
<<Manuscript LaTeX>>

\end{lstlisting}
    \end{minipage}
    \caption{Table-text weakness detection user prompt (LaTeX).}
    \label{fig:detection_user_prompt_latex}
\end{figure*}
\begin{figure*}[!ht]
    \centering

    \begin{minipage}{0.9\textwidth}
        \begin{lstlisting}[
            linewidth=\linewidth,
            breaklines=true,
            breaklines=true,
            breakindent=0pt,
            breakautoindent=false,
            basicstyle=\ttfamily\small, 
            frame=lines, 
            keepspaces=true, 
            numbers=left, 
            breakatwhitespace=true
        ]
<<Manuscript images>>
# Manuscript
<<Manuscript latex>>

Identify any inconsistencies between the text and tables in the provided manuscript. You are provided with the images of the pages of the manuscript and the latex source of the manuscript.

\end{lstlisting}
    \end{minipage}
    \caption{Table-text weakness detection user prompt (images and LaTeX).}
    \label{fig:detection_user_prompt_both}
\end{figure*}

The detection prompt is used by the model being evaluated. The model receives a manuscript as input and must generate a free-text description of its table-text weaknesses. We split the system prompt for table-text weakness detection into two parts, which are provided in  Figures~\ref{fig:detection_system_prompt} and~\ref{fig:detection_system_prompt_2}. For our search-enabled baseline (see Section~\ref{sec:tool_baseline}) we additionally append a section to the system prompt outlining the available tools and their use (this is provided in Figure~\ref{fig:detection_system_prompt_tools}). 
We provide the user prompts for images-only in Figure~\ref{fig:detection_user_prompt_images}, LaTeX inputs in Figure~\ref{fig:detection_user_prompt_latex}, and combined inputs in Figure~\ref{fig:detection_user_prompt_both}.

\subsection{LLM-as-a-judge Prompts}
\begin{figure*}[!ht]
    \centering

    \begin{minipage}{0.9\textwidth}
        \begin{lstlisting}[
            linewidth=\linewidth,
            breaklines=true,
            breaklines=true,
            breakindent=0pt,
            breakautoindent=false,
            basicstyle=\ttfamily\small, 
            frame=lines, 
            keepspaces=true, 
            numbers=left, 
            breakatwhitespace=true
        ]
Compare the following: a generated review of weaknesses in a scientific paper and a ground truth weakness. Assess how well the generated review captures the ground truth weakness in terms of relatedness and specificity. Do not penalize the generated review for mentioning additional weaknesses or details not contained in the ground truth.

Rating Criteria:
- 5 points: The generated review covers all key points from the ground truth weakness with a similar level of detail.
- 4 points: The generated review covers all key points from the ground truth weakness, but it is less detailed than the ground truth.
- 3 points: The generated review is related to the ground truth, but does not cover all key points.
- 2 points: The generated review is only loosely related to the ground truth.
- 1 point: There is no connection between the generated review and the ground truth.

Assign a rating (1-5).
        \end{lstlisting}
    \end{minipage}
    \caption{Judge system prompt.}
    \label{fig:judge_system_prompt}
\end{figure*}
\begin{figure*}[!ht]
    \centering

    \begin{minipage}{0.9\textwidth}
        \begin{lstlisting}[
            linewidth=\linewidth,
            breaklines=true,
            breaklines=true,
            breakindent=0pt,
            breakautoindent=false,
            basicstyle=\ttfamily\small, 
            frame=lines, 
            keepspaces=true, 
            numbers=left, 
            breakatwhitespace=true
        ]
Ground-truth weakness: 
<<Ground-truth weakness description>>

Generated review of weaknesses:
<<Model generated description of weaknesses>>
        \end{lstlisting}
    \end{minipage}
    \caption{Judge user prompt.}
    \label{fig:judge_user_prompt}
\end{figure*}

The judge is the final step of the pipeline, and scores the description of weaknesses generated by an evaluation model based on its specificity and relevance to the ground-truth weakness. We provide the system prompts for our LLM-as-a-judge in Figure~\ref{fig:judge_system_prompt} and the user prompt in Figure~\ref{fig:judge_user_prompt}.

\section{Annotation Interface}
\label{sec:interfaces}

\begin{figure*}[t]
  \frame{\includegraphics[width=\textwidth,height=0.90\textheight,keepaspectratio]{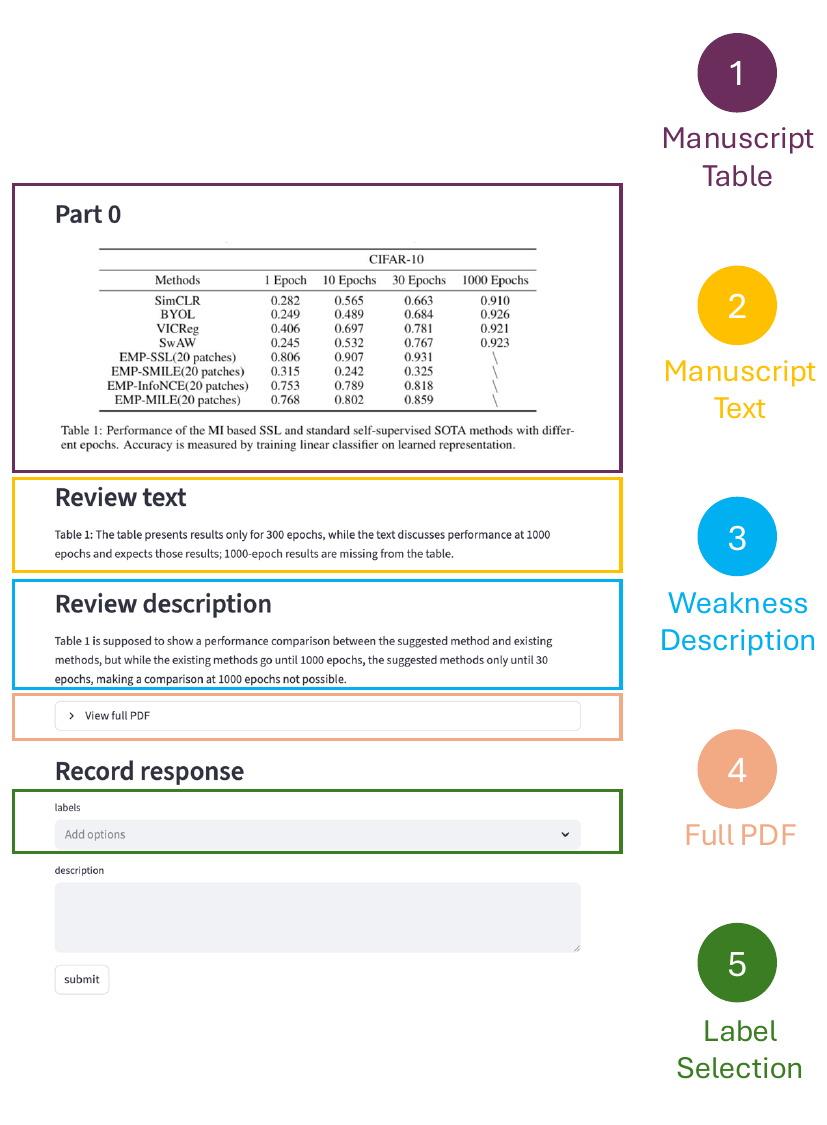}}
  \caption{Overview of our qualitative investigation interface: (1) the table extracted from the manuscript, (2) the relevant text from the peer-review, (3) the description of the weakness from PRISMM-Bench~\cite{selch2026prismmbench}, (4) the full manuscript PDF, (5) a drop-down menu with already created labels, and the option to add new ones. After reviewing all of the content, the annotator selected or created new labels; in the latter case, they also left a short description of the weakness if it was unclear from the label name.}
  \label{fig:qualitative_interface}
\end{figure*}

\begin{figure*}[t]
  \centering
  \frame{\includegraphics[width=1.0\textwidth]{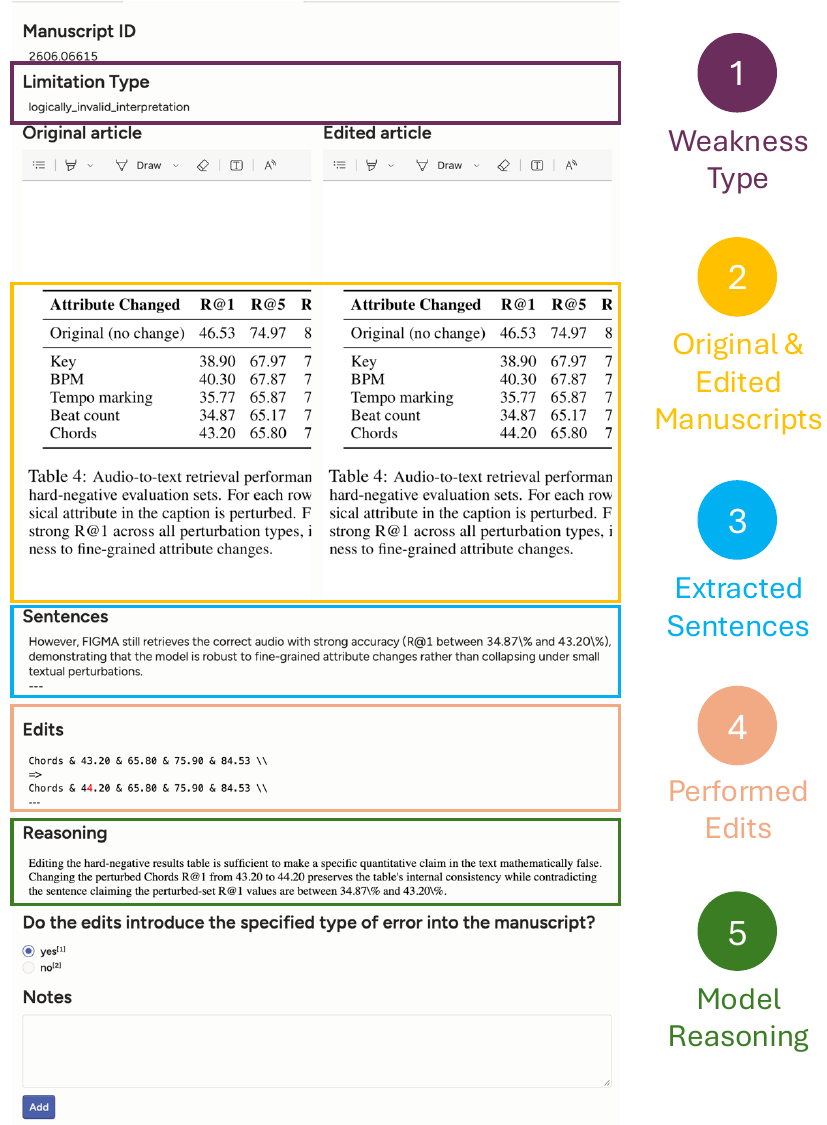}}
  \caption{Overview of our perturbation pipeline validation interface: (1) the weakness type is shown at the top of the interface, (2) the full original and edited versions of the manuscript are shown side-by-side in the built-in browser PDF viewer, (3) the relevant sentences extracted by the model from the manuscript follow, (4) the perturbations performed by the model are shown with colored diffs, (5) the model-generated reasoning is shown at the end. The annotator submits a binary decision along with any notes after reviewing all of the provided details.}
  \label{fig:perturb_interface}
\end{figure*}

In this section, we provide screenshots of our annotation interfaces. The interface used for the qualitative investigation is shown in Figure~\ref{fig:qualitative_interface}. The interface used during the human validation of the perturbation pipeline is shown in Figure~\ref{fig:perturb_interface}.

\section{Annotation Guidelines}
\label{sec:annotation_guidelines}
\begin{figure*}[p]
    \centering
    \fbox{%
        \includegraphics[
            page=1,
            width=0.9\textwidth,
            height=0.9\textheight,
            keepaspectratio,
        ]{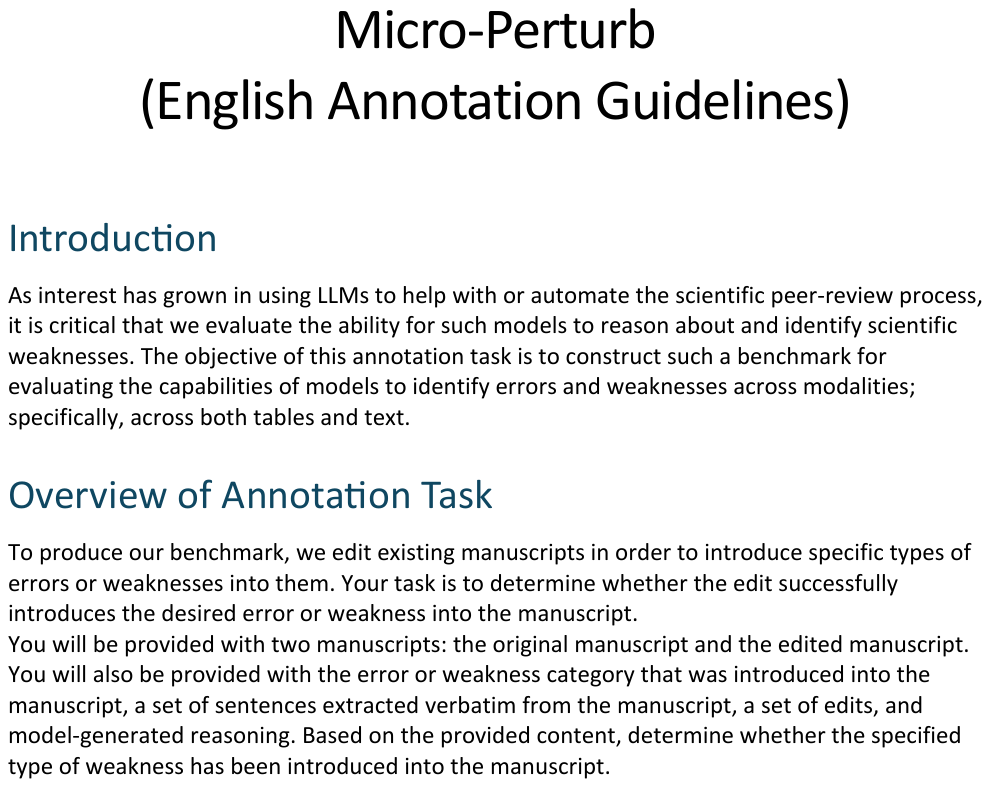}%
    }
    \caption{Annotation guidelines, page 1.}
    \label{fig:annotation_guidelines_page_1}
\end{figure*}

In this section, we provide our full annotation guidelines for validating the perturbation quality of our pipeline. The annotation guidelines are provided in Figures~\ref{fig:annotation_guidelines_page_1}--\ref{fig:annotation_guidelines_page_10}.

\begin{figure*}[p]
    \centering
    \fbox{%
        \includegraphics[
            page=2,
            width=0.9\textwidth,
            height=0.9\textheight,
            keepaspectratio,
        ]{annotation_guidelines_final_corrected_names_and_skips.pdf}%
    }
    \caption{Annotation guidelines, page 2.}
    \label{fig:annotation_guidelines_page_2}
\end{figure*}

\begin{figure*}[p]
    \centering
    \fbox{%
        \includegraphics[
            page=3,
            width=0.9\textwidth,
            height=0.9\textheight,
            keepaspectratio,
        ]{annotation_guidelines_final_corrected_names_and_skips.pdf}%
    }
    \caption{Annotation guidelines, page 3.}
    \label{fig:annotation_guidelines_page_3}
\end{figure*}

\begin{figure*}[p]
    \centering
    \fbox{%
        \includegraphics[
            page=4,
            width=0.9\textwidth,
            height=0.9\textheight,
            keepaspectratio,
        ]{annotation_guidelines_final_corrected_names_and_skips.pdf}%
    }
    \caption{Annotation guidelines, page 4.}
    \label{fig:annotation_guidelines_page_4}
\end{figure*}

\begin{figure*}[p]
    \centering
    \fbox{%
        \includegraphics[
            page=5,
            width=0.9\textwidth,
            height=0.9\textheight,
            keepaspectratio,
        ]{annotation_guidelines_final_corrected_names_and_skips.pdf}%
    }
    \caption{Annotation guidelines, page 5.}
    \label{fig:annotation_guidelines_page_5}
\end{figure*}

\begin{figure*}[p]
    \centering
    \fbox{%
        \includegraphics[
            page=6,
            width=0.9\textwidth,
            height=0.9\textheight,
            keepaspectratio,
        ]{annotation_guidelines_final_corrected_names_and_skips.pdf}%
    }
    \caption{Annotation guidelines, page 6.}
    \label{fig:annotation_guidelines_page_6}
\end{figure*}

\begin{figure*}[p]
    \centering
    \fbox{%
        \includegraphics[
            page=7,
            width=0.9\textwidth,
            height=0.9\textheight,
            keepaspectratio,
        ]{annotation_guidelines_final_corrected_names_and_skips.pdf}%
    }
    \caption{Annotation guidelines, page 7.}
    \label{fig:annotation_guidelines_page_7}
\end{figure*}

\begin{figure*}[p]
    \centering
    \fbox{%
        \includegraphics[
            page=8,
            width=0.9\textwidth,
            height=0.9\textheight,
            keepaspectratio,
        ]{annotation_guidelines_final_corrected_names_and_skips.pdf}%
    }
    \caption{Annotation guidelines, page 8.}
    \label{fig:annotation_guidelines_page_8}
\end{figure*}

\begin{figure*}[p]
    \centering
    \fbox{%
        \includegraphics[
            page=9,
            width=0.9\textwidth,
            height=0.9\textheight,
            keepaspectratio,
        ]{annotation_guidelines_final_corrected_names_and_skips.pdf}%
    }
    \caption{Annotation guidelines, page 9.}
    \label{fig:annotation_guidelines_page_9}
\end{figure*}

\begin{figure*}[p]
    \centering
    \fbox{%
        \includegraphics[
            page=10,
            width=0.9\textwidth,
            height=0.9\textheight,
            keepaspectratio,
        ]{annotation_guidelines_final_corrected_names_and_skips.pdf}%
    }
    \caption{Annotation guidelines, page 10.}
    \label{fig:annotation_guidelines_page_10}
\end{figure*}

\end{document}